\documentclass[10pt,twocolumn,letterpaper]{article}

\usepackage[pagenumbers]{cvpr}

\renewcommand{\paragraph}[1]{\vspace{.5em}\noindent\textbf{#1.}}

\usepackage{multirow}
\usepackage{pifont}

\usepackage{adjustbox}
\usepackage{pgfplots}
\pgfplotsset{compat=1.18}
\definecolor{bfBlue}{RGB}{0,114,178}
\definecolor{bfOrange}{RGB}{230,159,0}
\definecolor{bfGreen}{RGB}{0,158,115}
\definecolor{bfPurple}{RGB}{204,121,167}
\definecolor{bfVermillion}{RGB}{213,94,0}
\definecolor{bfGrey}{RGB}{110,110,110}
\usepgfplotslibrary{groupplots}
\usetikzlibrary{arrows.meta}

\definecolor{cvprblue}{rgb}{0.21,0.49,0.74}
\usepackage[pagebackref,breaklinks,colorlinks,allcolors=cvprblue]{hyperref}

\def\confName{CVPR}
\def\confYear{2027}

\title{MapMT: Boosting Label Efficiency of Vectorized HD Map Construction via Semi-Supervised Learning}
\author{
Jonas Merkert$^{1}$\quad
Jan-Hendrik Pauls$^{2}$\quad
Nils Alexander Rack$^{1}$\quad
Alexander Blumberg$^{1}$\\
Richard Schwarzkopf$^{1}$\quad
Frank Bieder$^{3}$\quad
Christoph Stiller$^{1}$\\[0.6em]
$^{1}$Karlsruhe Institute of Technology\quad
$^{2}$Parallel Domain\\
$^{3}$FZI Research Center for Information Technology\\
{\tt\small jonas.merkert@kit.edu}
}

\begin{document}
\maketitle
\begin{abstract}
Online HD map construction predicts vectorized map elements from onboard camera images, but supervised training requires costly map annotations.
Recent semi-supervised methods exploit unlabeled driving data through task-specific components such as scene reconstruction, temporal refinement, or repeated traversals of the same location.
We show that generic semi-supervised learning principles achieve stronger results once they are adapted to vectorized maps.
We present MapMT, a mean-teacher framework that combines consistency between clean teacher and strongly augmented student views, masking in image and BEV space, BEV feature consistency, and pseudo-label filtering with a Chamfer-distance NMS, together with a training schedule tailored to the EMA teacher.
MapMT requires no architectural changes and applies to the single-shot MapTRv2 and MapQR as well as the temporal StreamMapNet. On Argoverse~2, it consistently improves all three models across all fractions of labeled data, by up to 8.6, 6.4, and 8.7~mAP points, respectively, and increases label efficiency by up to $2.5\times$.
On nuScenes, MapTRv2 with MapMT matches the fully supervised baseline using half the labels and outperforms PseudoMapTrainer, which leverages additional datasets, sensors and models, across the majority of evaluation bins.

\end{abstract}

\section{Introduction}
\label{sec:intro}

\begin{figure*}[t]
  \centering
  \includegraphics[width=\textwidth]{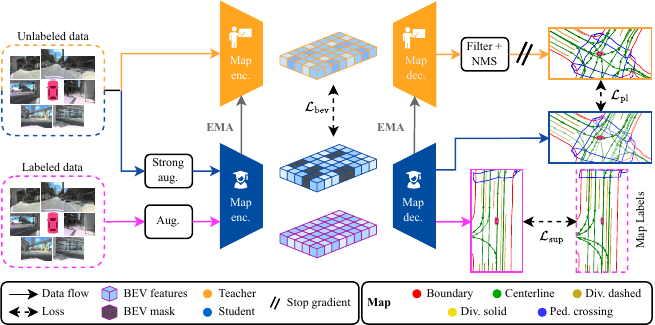}
  \caption{Overview of MapMT. An exponential moving average teacher generates filtered pseudo-labels from clean unlabeled images. The student learns from these pseudo-labels, labeled data, and BEV feature consistency.}
  \label{fig:mapmt_overview}
\end{figure*}

Autonomous driving requires HD maps to understand the static world that dictates where and how to drive, but creating and maintaining HD maps is expensive and prone to delays that make reliance on maps dangerous.
Online HD map construction~\cite{liao_maptrv2_2024,liu_mapqr_2024,yuan_streammapnet_2024} aims at solving this problem by predicting HD maps from onboard sensor data, such as cameras and LiDAR, using models trained on HD map annotations.
While this solves maintenance cost and update frequency, it only shifts the expensive creation of HD maps to the training time of online HD map construction models.

Since current models are already trained on city-scale map annotations and still leave considerable room for improvement, the question arises how to scale toward HD map foundation models, with cheap and abundant sensor data, but without the need for expensive ground truth HD map annotations.
Recently, several semi-supervised approaches have been proposed to improve label efficiency for online HD map construction, \ie to reduce the amount of labeled data required to reach a given performance.
However, they rely on specialized components like reconstruction~\cite{lowens_pseudomaptrainer_2025,lyu_maprf_2026}, temporal refinement~\cite{tsuchiya_pseudomaplabeler_2026}, or overlapping traversals~\cite{merkert_mapgclr_2026}.
In contrast, semi- and self-supervised learning in the image domain build on a few generic principles: an exponential moving average (EMA) teacher~\cite{tarvainen_meanteacher_2017,Grill_BYOL_2020}, weak--strong view consistency~\cite{fixmatch_kihyuk_2020,noisystudent_qizhe_2020}, masking as perturbation~\cite{devries2017improvedregularizationconvolutionalneural}, and feature self-distillation~\cite{Caron_DINO_2021,Grill_BYOL_2020}.
They need only unlabeled inputs and scale to large datasets.
Transferring them to vectorized maps is not straightforward: map elements are polyline sets matched one-to-one to queries, geometric augmentations must be consistent across cameras and labels, and redundant set predictions need to be filtered.

In this paper, we propose MapMT, a semi-supervised framework that transfers these principles to online vectorized HD map construction.
Built on a mean-teacher foundation, MapMT combines geometry-preserving strong augmentation, masking in image space with GridMask~\cite{chen2024gridmaskdataaugmentation} and in BEV space with cutout~\cite{devries2017improvedregularizationconvolutionalneural}, a BEV feature consistency loss, and pseudo-label filtering with an NMS on the Chamfer distance.
We further find that the EMA teacher requires a schedule that differs from supervised training: a flat learning rate combined with an increasing EMA momentum improves mAP by 2.8~points over the standard schedule.
As it requires no architectural changes, we apply it to the single-shot MapTRv2~\cite{liao_maptrv2_2024} and MapQR~\cite{liu_mapqr_2024} models and the temporal StreamMapNet~\cite{yuan_streammapnet_2024}.
Evaluated on Argoverse~2~\cite{wilson_argoverse2_2021} and nuScenes~\cite{caesar_nuscenes_2020} with 2.5\%--50\% labeled data, MapMT achieves a label efficiency gain of up to 2.5, \ie, the supervised baseline requires up to $2.5 \times$ as much labeled data to reach the same mAP.

\noindent In summary, our contributions are:
\begin{itemize}
    \item We propose MapMT, which transfers generic semi-supervised learning principles to vectorized online HD map construction without architectural changes or map-specific supervision.
    \item We design the adaptations, namely BEV cutout, a Chamfer-distance NMS for pseudo-labels, and a training schedule tailored to the EMA teacher, and analyze the contribution of each principle per map class.
    \item Across two datasets, three architectures, and three data splits, MapMT consistently improves the supervised baseline and regularly outperforms existing, specialized semi-supervised methods, without requiring repeated traversals, scene reconstruction, or models trained on auxiliary datasets.
\end{itemize}

\section{Related work}
\label{sec:related_work}

\subsection{Online HD Map Construction}

Online HD map construction predicts vectorized road elements directly from onboard sensor observations. MapTRv2 formulates the task as end-to-end set-based prediction and improves the construction of map instances and their geometries~\cite{liao_maptrv2_2024}. MapQR further enhances vectorized construction with queries derived from point sets~\cite{liu_mapqr_2024}, while MapGR learns a global representation from map queries~\cite{qiu_mapgr_2026}. For temporal mapping, StreamMapNet introduces a streaming architecture for online inference~\cite{yuan_streammapnet_2024}, and MapTracker maintains temporally consistent predictions through strided memory fusion~\cite{chen_maptracker_2024}. Other approaches exploit additional priors: AMap distills future information to obtain ahead-aware predictions~\cite{li_amap_2025}, SDTagNet incorporates text-annotated navigation maps~\cite{immel_sdtagnet_2025}, and PriorDrive encodes vectorized prior maps~\cite{Zeng_priordrive_2026}. These methods improve mapping by refining the model, temporal context, or available priors. In contrast, we focus on improving training through unlabeled sensor data while retaining the underlying model.

\subsection{Semi-Supervised Learning}

Mean Teacher was introduced for image classification, using an exponential moving average (EMA) of the student as a stable teacher for unlabeled samples~\cite{tarvainen_meanteacher_2017}.
The student-teacher principle was then transferred to object detection, where filtered teacher predictions serve as pseudo-labels for a strongly augmented student~\cite{Xu_2021_softteacher,zhang_semidetr_2023}.
More recently, it has been extended to tasks with geometric structure, such as 3D object detection~\cite{zhao_sess_2020,liu_HSSDA_2023} and BEV semantic segmentation~\cite{zhu_semibevseg_2024,ishikawa_pct_2024}, where augmentations and pseudo-labels must remain consistent with the scene geometry.

For online mapping, Lilja et al. apply a student-teacher framework to BEV map segmentation, which classifies each cell of a fixed BEV grid into map classes~\cite{lilja_semisupervisedmapping_2025}.
They combine photometric, CutOut, and BEV feature dropout augmentations with a BEV feature similarity loss and fuse teacher pseudo-labels from multiple samples to improve their reliability.
PseudoMapLabeler generates pseudo-labels offline with a fixed temporal teacher trained on the labeled set~\cite{tsuchiya_pseudomaplabeler_2026}.
It accumulates the teacher predictions of a scene into Beta-distribution confidence maps, feeds the refined maps back to the teacher as priors, and clips unreliable segments of map elements.
The resulting labels pretrain a student of the same or a single-frame architecture such as MapTR.
PseudoMapTrainer avoids HD map annotations by reconstructing the road surface with Gaussian splatting, using LiDAR points to constrain its height, and deriving semantics from a Mask2Former model trained on Mapillary Vistas~\cite{lowens_pseudomaptrainer_2025}.
The resulting pseudo-labels pretrain an online model with a mask-aware assignment and loss.
MapGCLR does not generate pseudo-labels, but enforces geospatial consistency between BEV features of overlapping traversals with a contrastive objective~\cite{merkert_mapgclr_2026}.

In contrast to Lilja et al.~\cite{lilja_semisupervisedmapping_2025}, MapMT does not classify grid cells but regresses the continuous point coordinates of vectorized polylines. Its pseudo-labels therefore cannot supervise the student cell by cell on a shared grid but must be matched to the predictions as sets of map instances.
Unlike PseudoMapLabeler and PseudoMapTrainer, MapMT generates pseudo-labels online with an EMA teacher of the same architecture as the student, rather than with temporally refined teacher labels or a neural scene reconstruction, and without offline post-processing.
It requires neither additional labeled data nor LiDAR, does not rely on overlapping traversals like MapGCLR, and can be applied to any existing online map construction model.

\section{Methodology}
\label{sec:methodology}

\subsection{Problem Formulation}
\label{sec:method_problem}

Online vectorized HD map construction aims to predict a set of map elements from surround-view camera images. Each map element consists of a semantic class~$c_i$ and a polyline $\mathbf{P}_i$ representing its geometry. The map is defined as $\mathcal{M} = \{(c_i, \mathbf{P}_i)\}_{i=1}^{N}$, where $N$ denotes the number of map elements.

\noindent
We consider a semi-supervised setting with a labeled dataset $\mathcal{D}_l = \{(\mathbf{x}, \mathcal{M})\}$ and an unlabeled dataset $\mathcal{D}_u = \{\mathbf{x}\}$ from disjoint driving logs. Here, $\mathbf{x}$ contains the camera images $\mathbf{I}$ and, when required by the detector, pose information $\mathbf{p}$.
\noindent
Recent online map construction models typically follow an encoder-decoder structure. The encoder extracts image features and transforms them into a bird's-eye-view (BEV) representation, while the decoder predicts class-labeled polylines from the BEV features. In this work, we consider the single-shot detectors MapTRv2 and MapQR, as well as the temporal detector StreamMapNet.

\subsection{Overview of MapMT}
\label{sec:method_overview}

To leverage unlabeled driving data for online HD map construction, we propose MapMT, a semi-supervised training framework based on Mean Teacher~\cite{tarvainen_meanteacher_2017}. As shown in~\cref{fig:mapmt_overview}, MapMT combines a supervised learning branch with a student-teacher branch for unlabeled data. The student and teacher share the same detector architecture, with parameters $\theta_\text{S}$ and $\theta_\text{T}$, respectively. While the student is updated through gradient descent, the teacher receives no gradients. Instead, its parameters are updated as an exponential moving average (EMA) of the student parameters:
\begin{equation}
\theta_\text{T} \leftarrow m\,\theta_\text{T} + (1-m)\,\theta_\text{S},
\end{equation}
where $m$ denotes the EMA momentum.

\paragraph{Supervised Learning Branch}
For each training batch, we sample labeled and unlabeled frames from $\mathcal{D}_l$ and $\mathcal{D}_u$ using a fixed ratio. The labeled samples are augmented with the standard pipeline of the respective base detector and passed through the student map encoder and decoder. Given a labeled sample~$(\mathbf{x}, \mathcal{M})$, the resulting predictions are supervised using the ground truth map elements $\mathcal{M}$ and the standard loss of the underlying detector.

\paragraph{Student-Teacher Branch}
For an unlabeled sample~$\mathbf{x}$, the teacher receives the clean camera images~$\mathbf{I}$, while the student receives an augmented view~$\mathbf{I}^\text{S}$ with photometric distortion and masking in image and BEV space (\cref{sec:method_augmentation}).
The teacher predictions on~$\mathbf{I}$ are filtered into pseudo-labels~$\hat{\mathcal{M}}$ (\cref{sec:method_pseudo_labels}), which supervise the student predictions on~$\mathbf{I}^\text{S}$ through a pseudo-label loss~$\mathcal{L}_\text{pl}$.
In addition, a BEV consistency loss~$\mathcal{L}_\text{bev}$ encourages the student to produce BEV features consistent with those of the teacher.
Both unsupervised losses are combined with the supervised loss~$\mathcal{L}_\text{sup}$ in the training objective (\cref{sec:method_objective}), and the teacher is updated as an EMA of the student (\cref{sec:method_schedule}).
MapMT uses the polyline predictions and BEV features of the underlying detector without modifying its architecture.
This enables its application to different map construction models, including both single-shot and temporal detectors.

\subsection{Teacher and Student Views}
\label{sec:method_augmentation}

\paragraph{Teacher View}
Semi-supervised methods for image classification and object detection typically apply weak geometric augmentations, such as flipping, rotation, or scaling, to the teacher input~\cite{tarvainen_meanteacher_2017,fixmatch_kihyuk_2020,Xu_2021_softteacher}. The base map detectors are trained without geometric augmentation, so their predictions on geometrically augmented inputs may be less reliable. Furthermore, in multi-view HD map construction, geometric transformations require consistent treatment of the camera images and calibration, as well as a corresponding transformation of the pseudo-labels. Following Noisy Student~\cite{noisystudent_qizhe_2020}, which generates pseudo-labels with an unperturbed teacher, we therefore use the identity transformation for the teacher view~$\mathbf{I}$: the teacher receives the same preprocessed images as at inference time.

\paragraph{Student View}
Prior work has demonstrated the importance of strong student perturbations for semi-supervised learning~\cite{fixmatch_kihyuk_2020,noisystudent_qizhe_2020,Xu_2021_softteacher}. We apply photometric distortion with wider parameter ranges than in the supervised pipeline to vary image appearance while preserving scene geometry. Additionally, we employ two masking augmentations. In image space, GridMask~\cite{chen2024gridmaskdataaugmentation} simulates occlusions, \eg by other vehicles. In BEV space, we apply Cutout~\cite{devries2017improvedregularizationconvolutionalneural} to the BEV features before the decoder, using rectangular patches aligned with the driving direction. This extends BEV-space perturbations used in semi-supervised BEV perception, such as cell-wise BEV feature dropout~\cite{ishikawa_pct_2024,lilja_semisupervisedmapping_2025} and BEV patch shuffling~\cite{liu_HSSDA_2023}, to contiguous occlusion-like regions. Both masks encourage the student to infer occluded map elements from the surrounding context.
As the student augmentations preserve spatial alignment, the teacher and student views share the same coordinate frame. Consequently, the teacher pseudo-labels can directly supervise the student without coordinate transformation.

\paragraph{Temporal Detectors}
StreamMapNet propagates BEV features and queries of previous frames through a streaming memory. We therefore sample labeled and unlabeled data as streams of consecutive frames, each assigned to a fixed batch slot, so that labeled and unlabeled sequences never share a memory slot. Teacher and student maintain separate memory buffers: the teacher propagates its memory over the clean frames of the unlabeled streams, the student over its augmented frames. As the memories are not model parameters, they are not affected by the EMA update. To keep the appearance consistent across fused frames, the photometric distortion parameters of the student view are drawn once per clip and camera.

\subsection{Pseudo-Label Generation}
\label{sec:method_pseudo_labels}

\begin{figure*}[t]
  \centering
  \pgfplotstableread{
  frac  mtvS  mtvM  qrS   qrM   smnS  smnM
  2.5   8.9   15.1  8.1   11.4  10.4  16.7
  5     16.1  24.7  14.0  17.7  18.5  27.2
  10    25.5  33.2  21.6  27.9  27.2  35.9
  20    33.1  41.1  30.2  35.3  38.0  45.3
  50    44.8  49.9  41.3  45.6  48.6  52.2
  100   51.0  nan   48.2  nan   54.5  nan
  }\smnResAVtwo
  \pgfplotstableread{
  frac  mtvS  mtvM
  2.5   4.0   7.7
  5     8.5   13.5
  10    13.0  19.1
  20    19.0  24.2
  50    24.5  28.7
  100   28.7  nan
  }\smnResNusc
  \pgfplotsset{
    resaxis/.style={
      xmode=log, xmin=2, xmax=120,
      xtick={2.5,5,10,20,50,100}, xticklabels={2.5,5,10,20,50,100},
      xlabel={Labeled data [\%]}, ylabel={mAP},
      label style={font=\footnotesize}, tick label style={font=\footnotesize},
      title style={font=\footnotesize, yshift=-4pt},
      xlabel style={yshift=3pt}, ylabel style={yshift=-3pt},
      xticklabel style={yshift=1pt}, yticklabel style={xshift=1pt},
      ymajorgrids, grid style={line width=0.2pt, draw=black!12},
      axis line style={draw=black!60}, tick style={draw=black!60},
      every axis plot/.append style={line width=1pt, mark size=1.6pt},
      unbounded coords=discard,
    },
    ressup/.style={dashed, mark options={solid, fill=white}},
    resmt/.style={solid},
    resMTV/.style={color=bfBlue, mark=*},
    resQR/.style={color=bfOrange, mark=square*},
    resSMN/.style={color=bfGreen, mark=triangle*},
    /tikz/effarrow/.style={-{Stealth[length=4pt]}, line width=0.8pt, draw=black!45,
      shorten <=1.5pt, shorten >=2.5pt,
      preaction={draw=white, line width=2.2pt, -{Stealth[length=5pt]}}},
    /tikz/efflabel/.style={font=\scriptsize, text=black!55, inner sep=1pt, fill=white,
      fill opacity=0.8, text opacity=1},
  }
  \begin{tikzpicture}
    \begin{groupplot}[group style={group size=4 by 1, horizontal sep=0.9cm},
      resaxis, width=0.287\textwidth, height=0.25\textwidth, ymin=0, ymax=60]
    \nextgroupplot[title={(a) AV2, MapTRv2~\citep{liao_maptrv2_2024}},
      legend style={font=\scriptsize, draw=none, fill=none,
        /tikz/every even column/.append style={column sep=6pt}},
      legend cell align=left, legend columns=5, legend to name=smnResLegend]
      \addlegendimage{resMTV, resmt}\addlegendentry{MapTRv2}
      \addlegendimage{resQR, resmt}\addlegendentry{MapQR}
      \addlegendimage{resSMN, resmt}\addlegendentry{StreamMapNet}
      \addlegendimage{black!60, solid, line width=1pt}\addlegendentry{MapMT}
      \addlegendimage{black!60, dashed, line width=1pt}\addlegendentry{Supervised baseline}
      \addplot[resMTV, ressup] table[x=frac, y=mtvS] {\smnResAVtwo};
      \addplot[resMTV, resmt]  table[x=frac, y=mtvM] {\smnResAVtwo};
      \draw[effarrow] (axis cs:20.16,33.2) -- (axis cs:10,33.2)
        node[efflabel, anchor=east, xshift=-2.5pt, yshift=2pt] {$2.0\times$};
    \nextgroupplot[title={(b) AV2, MapQR~\citep{liu_mapqr_2024}}, yticklabels={}, ylabel={}]
      \addplot[resQR, ressup] table[x=frac, y=qrS] {\smnResAVtwo};
      \addplot[resQR, resmt]  table[x=frac, y=qrM] {\smnResAVtwo};
      \draw[effarrow] (axis cs:16.62,27.9) -- (axis cs:10,27.9)
        node[efflabel, anchor=east, xshift=-2.5pt, yshift=2pt] {$1.7\times$};
    \nextgroupplot[title={(c) AV2, StreamMapNet~\citep{yuan_streammapnet_2024}}, yticklabels={}, ylabel={}]
      \addplot[resSMN, ressup] table[x=frac, y=smnS] {\smnResAVtwo};
      \addplot[resSMN, resmt]  table[x=frac, y=smnM] {\smnResAVtwo};
      \draw[effarrow] (axis cs:10.0,27.2) -- (axis cs:5,27.2)
        node[efflabel, anchor=east, xshift=-2.5pt, yshift=2pt] {$2.0\times$};
    \nextgroupplot[title={(d) nuScenes, MapTRv2~\citep{liao_maptrv2_2024}}, ymax=32, ylabel={}]
      \addplot[resMTV, ressup] table[x=frac, y=mtvS] {\smnResNusc};
      \addplot[resMTV, resmt]  table[x=frac, y=mtvM] {\smnResNusc};
      \draw[effarrow] (axis cs:47.56,24.2) -- (axis cs:20,24.2)
        node[efflabel, anchor=east, xshift=-2.5pt, yshift=2pt] {$2.4\times$};
    \end{groupplot}
  \end{tikzpicture}\\[-2pt]
  \ref*{smnResLegend}
  \caption{mAP over the fraction of labeled data on the StreamMapNet split~\citep{yuan_streammapnet_2024} of (a--c) Argoverse~2 (AV2)~\citep{wilson_argoverse2_2021} and (d) nuScenes~\citep{caesar_nuscenes_2020}.
  Dashed: supervised baseline with the same batch size, trained on the labeled subset only (100\%: fully supervised). Solid: MapMT, which additionally uses the remaining data without labels.
  Arrows mark the label efficiency gain where it is largest.}
  \label{fig:smn_results}
\end{figure*}
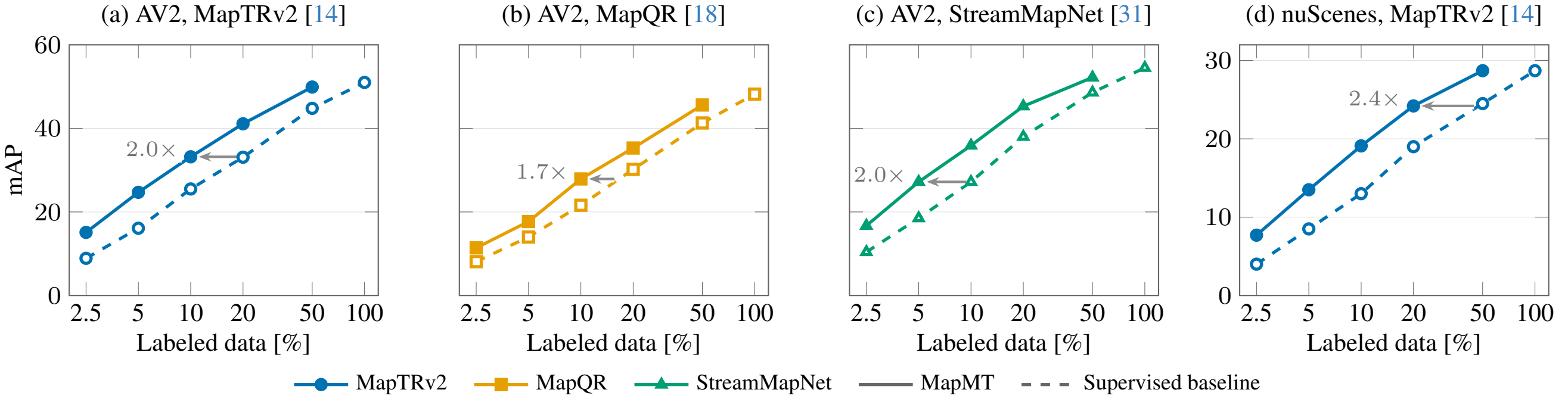

Given the teacher view~$\mathbf{I}$, the teacher performs a regular forward pass, and we decode the predictions of the last decoder layer with the standard post-processing of the underlying detector. The classification logits are converted to confidence scores using a sigmoid. For MapTRv2 and MapQR, this selects the top-$K$ query-class pairs across all queries and classes, whereas StreamMapNet assigns each query its highest-scoring class. Each resulting candidate $(c_i, \mathbf{P}_i, s_i)$ consists of a class, a polyline in BEV coordinates, and a confidence score.

\paragraph{Confidence Filtering}
Since the fixed number of candidates typically exceeds the number of map elements in a scene, many candidates have low confidence. In the Hungarian matching, pseudo-labels are treated as ground truth: each is assigned to a student query, which is then trained to predict this map element, while unassigned queries are trained as background. To prevent uncertain candidates from being learned as map elements, we discard candidates with a score below a threshold~$\tau$.

\paragraph{Chamfer-Distance NMS}
Despite one-to-one matching during training, set-prediction detectors can produce near-duplicate polylines that pass confidence filtering. These duplicates would be matched to separate student queries and encourage duplicate predictions. Prior work removes such duplicates with NMS on task-specific overlap measures: box IoU for pseudo-labels in Semi-DETR~\cite{zhang_semidetr_2023}, line IoU in lane detection~\cite{Dong2026TopologyAwareLD}, and buffered IoU in GlobalMapNet~\cite{shi2024globalmapnet}, which approximates the Chamfer distance by inflating polylines to polygons. We instead apply class-wise NMS directly on the symmetric Chamfer distance: a candidate is suppressed if its distance to a higher-scoring retained candidate of the same class is below~$\delta$. This matches the criterion of the evaluation metric, requires a single threshold in metric units, and can be directly computed from the predicted point sets. The class and geometry of the remaining candidates form the pseudo-label set~$\hat{\mathcal{M}}$.

\subsection{Training Objective}
\label{sec:method_objective}

\paragraph{Supervised and Pseudo-Label Losses}
For labeled samples, we use the standard loss~$\mathcal{L}_\text{sup}$ of the underlying detector. For unlabeled samples, the pseudo-label loss~$\mathcal{L}_\text{pl}$ uses the same one-to-one matching loss, with the pseudo-labels~$\hat{\mathcal{M}}$ as ground truth at all decoder layers. It keeps all terms and weights of the detector, \ie the classification loss, the point regression loss, and the direction loss of MapTRv2. The pseudo-labels act as hard targets and are not weighted by the teacher confidence. We omit the one-to-many branch and auxiliary segmentation losses used by MapTRv2~\cite{liao_maptrv2_2024} and MapQR~\cite{liu_mapqr_2024}: replicating each target $k$~times can amplify pseudo-label errors, while segmentation targets rasterized from the polylines inherit these errors.

\paragraph{BEV Feature Consistency}
Omitting the segmentation losses removes a direct training signal on the encoder's BEV features. Motivated by MapGCLR~\cite{merkert_mapgclr_2026}, we encourage consistency between the student and teacher BEV features of the same sample under different augmentations. Given student features~$\mathbf{F}^\text{S}$ before BEV cutout and teacher features~$\mathbf{F}^\text{T}$, we minimize the cosine distance across all $H \times W$ BEV cells:
\begin{equation}
    \mathcal{L}_\text{bev} = \frac{1}{HW}\sum_{j=1}^{HW}\Big(1 - \cos\big(\mathbf{f}^\text{S}_j, \text{sg}(\mathbf{f}^\text{T}_j)\big)\Big),
\end{equation}
where $\text{sg}(\cdot)$ denotes the stop-gradient operation.

\paragraph{Total Loss}
The student is optimized using the weighted sum of the supervised and unsupervised losses:
\begin{equation}
    \mathcal{L} = \lambda_s\,\mathcal{L}_\text{sup} + \lambda_u(t)\,\big(\mathcal{L}_\text{pl} + \lambda_\text{bev}\,\mathcal{L}_\text{bev}\big),
\end{equation}
where $\lambda_s$, $\lambda_u(t)$, and $\lambda_\text{bev}$ are loss weights. To avoid loss spikes when introducing pseudo-labels, the unsupervised weight~$\lambda_u(t)$ is ramped up from zero to its final value~$\lambda_u^\text{end}$ using a cosine schedule.

\subsection{Training Schedule}
\label{sec:method_schedule}

\paragraph{Two-Stage Training}
To avoid training on pseudo-labels from a randomly initialized teacher, we first train the student on labeled data only. We then initialize the teacher as a copy of the warmed-up student and begin semi-supervised training in a second stage.

\paragraph{Learning Rate}
A cosine learning rate decay over the full training reduces student updates throughout training, limiting the trajectory available for EMA averaging. We therefore use a constant learning rate followed by a cosine decay over the final iterations (see supplementary material).

\paragraph{EMA Momentum}
A fixed EMA momentum trades off a rapidly adapting teacher against a stable one. To let the teacher follow the student early in training while averaging over a longer window later, we increase the momentum~$m$ using a cosine schedule, following BYOL~\cite{Grill_BYOL_2020}:
\begin{equation}
    m(t) = m_\text{end} - (m_\text{end} - m_\text{start})\,\frac{1 + \cos(\pi t / t_\text{end})}{2},
\end{equation}
where $t$ and $t_\text{end}$ denote the current and final iteration. The teacher thus averages over the student weights of roughly the last $1/(1-m)$ iterations, which we refer to as the EMA horizon.

\section{Evaluation}
\label{sec:evaluation}

\providecommand{\qualfigdir}{figs}
\providecommand{\qualfigdirrot}{figs_rot90}
\begin{figure*}[t]
  \centering
  \includegraphics[width=\linewidth,height=0.92\textheight,keepaspectratio]{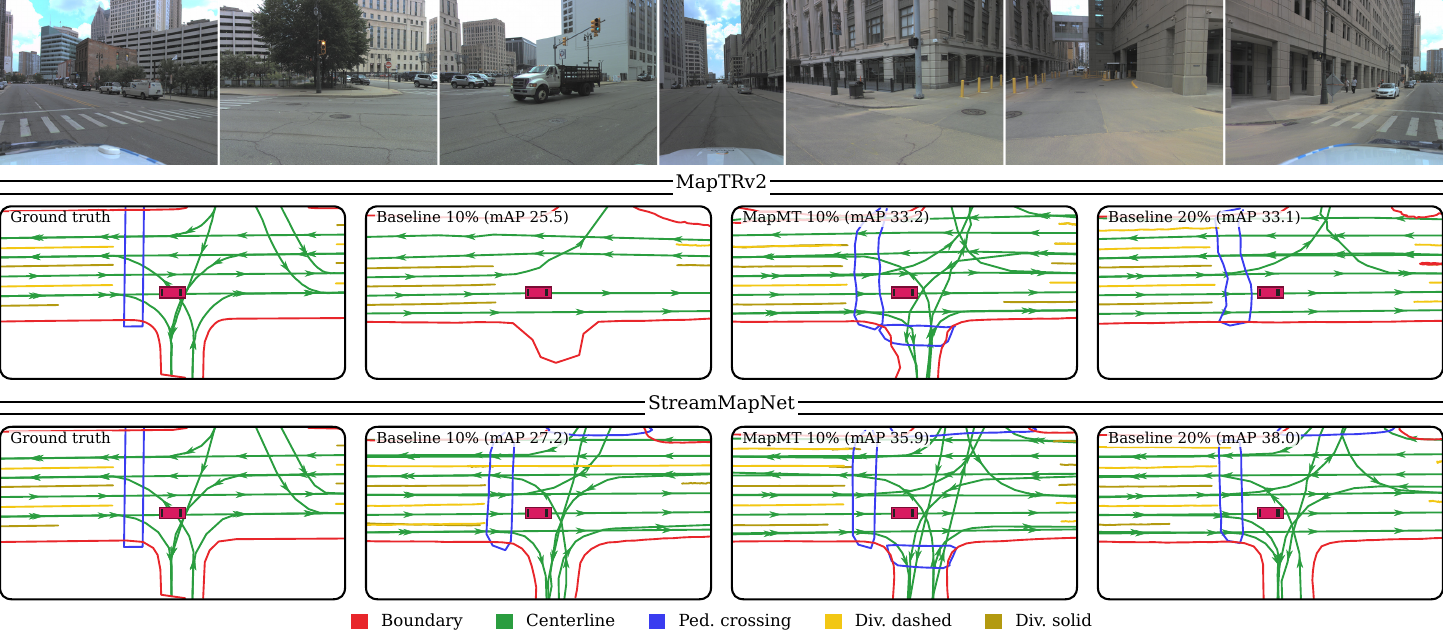}
  \caption{Qualitative results:
    Top: the seven ring cameras. Rows: MapTRv2 and StreamMapNet. Columns: ground truth, baseline (10\%),
    MapMT (10\%) and baseline (20\%). Driving direction to the right. MapMT recovers intersection structure that the baseline misses.}
  \label{fig:qual_10pct_combined_maptrv2_streammapnet_rot90}
\end{figure*}

\subsection{Experimental Setup}
\label{sec:eval_datasets}

\paragraph{Datasets and Splits}
We evaluate MapMT on Argoverse~2~\cite{wilson_argoverse2_2021} and nuScenes~\cite{caesar_nuscenes_2020}. Both provide vehicle poses, surround-view images, and HD map annotations, with seven and six cameras, respectively. We use Argoverse~2 as our primary dataset due to its broader geographic coverage and higher camera frame rate. Our main results use the geographically disjoint StreamMapNet split~\cite{yuan_streammapnet_2024}. For comparison with MapGCLR~\cite{merkert_mapgclr_2026} and PseudoMapTrainer~\cite{lowens_pseudomaptrainer_2025}, we additionally evaluate on the Argoverse~2 multi-drive split~\cite{merkert_mapgclr_2026} and the nuScenes geographical split~\cite{Lilja_geosplit_2024}.

\paragraph{Labeled Subsets}
To evaluate different annotation budgets, we use nested labeled subsets of complete logs for Argoverse~2 and scenes for nuScenes. Except for the multi-drive split~\cite{merkert_mapgclr_2026}, which we adopt unchanged, we sample them randomly and stratified by city or location, with at least one log or scene per stratum, and use the remaining training data as unlabeled data. Split statistics are provided in the supplementary material.

\paragraph{Metrics}
On Argoverse~2, we evaluate dashed dividers, solid dividers, boundaries, centerlines, and pedestrian crossings as 3D polylines. On nuScenes, we evaluate dividers, boundaries, and pedestrian crossings as 2D polylines. For both datasets, the perception range is $60\times30$\,m. We compute average precision (AP) per class at Chamfer distance thresholds of 0.5\,m, 1.0\,m, and 1.5\,m, average over the thresholds, and report the mean across classes as mAP. Following MapTRv2~\cite{liao_maptrv2_2024}, we evaluate every fourth Argoverse~2 validation frame and all nuScenes validation keyframes. We report the best periodically evaluated checkpoint for all models, using the EMA teacher for MapMT.

\paragraph{Label Efficiency}
To summarize the gain over all fractions of labeled data, we report the label efficiency gain, defined as the factor by which the supervised-only baseline requires more labeled data to reach the mAP of a semi-supervised method.
Since the baseline is only evaluated at discrete fractions, we linearly interpolate its mAP between neighboring fractions on a logarithmic scale.

\subsection{Implementation Details}
\label{sec:eval_implementation}

\paragraph{Architectures and Training Setup}
We apply MapMT to the single-shot detectors MapTRv2~\cite{liao_maptrv2_2024} and MapQR~\cite{liu_mapqr_2024}, and the temporal detector StreamMapNet~\cite{yuan_streammapnet_2024}. All use a ResNet-50 backbone~\cite{He_Resnet_2016}. MapTRv2 and MapQR use LSS~\cite{philion2020lift} for lifting, while StreamMapNet uses BEVFormer~\cite{li2022bevformer}.
All models are trained on four A100 GPUs with a global batch size of 24. MapMT uses one labeled and five unlabeled samples per GPU, whereas the supervised baselines use labeled samples only. We use AdamW with a batch-size-scaled learning rate of $4.5\times10^{-4}$. The baselines use their standard augmentation pipeline and a cosine learning rate decay. MapMT uses a constant learning rate with cosine decay over the final 10\% of iterations and the final EMA horizon is set to 10\% of the training iterations. The chosen hyperparameters are listed in the supplementary material.

\paragraph{StreamMapNet Split}
We train each model until its validation mAP saturates and report the best evaluation of each run.
A shared schedule in labeled epochs is not meaningful, since the supervised baselines process 24 labeled frames per iteration, while MapMT processes four labeled and 20 unlabeled frames.
For the supervised baselines, we train for 24 epochs on the full Argoverse~2 dataset ($\approx$117k iterations) and 48 epochs on the full nuScenes dataset ($\approx$56k iterations), and scale the number of iterations with the square root of the number of labeled frames for smaller subsets.
This empirical rule balances the cosine learning rate schedule, which decays too early for short budgets and overfits small subsets for long ones.
MapMT is less sensitive to the budget due to its flat learning rate and EMA teacher.
We therefore use 25k, 50k, 75k, 100k, and 125k iterations for 2.5\%, 5\%, 10\%, 20\%, and 50\% labeled data on both datasets, preceded by a supervised warm-up of four labeled epochs on Argoverse~2 and eight on nuScenes.

\paragraph{Multi-Drive Split}
Following MapGCLR~\cite{merkert_mapgclr_2026}, we train the baselines for 12 labeled epochs. The MapMT budget scales linearly with the labeled fraction, from 12k iterations (about 12 labeled epochs) at 2.5\% to 94k at 20\%, preceded by a supervised warm-up of 5\% of this budget. We ramp up the unsupervised loss weight over half a labeled epoch, capped at 2000 iterations.

\paragraph{Geographical Split}
We train on the geographical split~\cite{Lilja_geosplit_2024} using the same protocol as for the nuScenes StreamMapNet split. For comparison with PseudoMapTrainer (PMT)~\cite{lowens_pseudomaptrainer_2025}, epochs and iterations are not directly comparable: PMT first pretrains for 24 epochs on pseudo-labels of the full training set and then fine-tunes for 24 epochs on the labeled subset. We compare the number of samples seen, calculated as the number of iterations multiplied by the batch size. This count includes both labeled and unlabeled samples, as well as samples seen during the supervised warm-up. For each labeled fraction, we report the best MapMT validation checkpoint that has seen no more samples than PMT.

\subsection{Results on the StreamMapNet Split}
\label{sec:eval_smn}

\paragraph{Argoverse~2}
MapMT improves MapTRv2~\cite{liao_maptrv2_2024}, MapQR~\cite{liu_mapqr_2024}, and the temporal StreamMapNet~\cite{yuan_streammapnet_2024} at every fraction of labeled data, by up to 8.7~mAP (\cref{fig:smn_results}a--c).
The gains are largest with 5\% to 20\% labeled data and decrease with 50\%, where the baselines approach full supervision.
MapMT reduces the required labeled data by a factor of up to 2.0 for MapTRv2 and StreamMapNet and up to 1.7 for MapQR.
The gains shift between classes as labels grow.
With few labels, MapMT mainly improves large and distinct boundaries.
With more labels, the gains move to dashed dividers, which need a more accurate teacher.
For MapTRv2, the boundary gain drops from 14.2 to 1.9~AP between 5\% and 50\%, while the dashed divider gain rises from 4.8 to 7.9~AP.
Accordingly, MapQR gains less, since its baseline is particularly weak on dividers with few labels.
StreamMapNet gains as much as MapTRv2 with 2.5\% and 5\% labeled data and more with 10\% (8.7 \vs 7.7~mAP).
With 50\%, it gains least of all three models, possibly because its baseline is the strongest.

\paragraph{Qualitative Results}
In \cref{fig:qual_10pct_combined_maptrv2_streammapnet_rot90}, the baselines with 10\% labeled data miss parts of the intersection, most clearly for MapTRv2.
With MapMT, both models predict the intersection more completely and closely resemble the baselines trained on 20\%.
As a failure mode, both models predict an extra pedestrian crossing on the right and duplicate centerlines at the side road.

\paragraph{nuScenes}
On nuScenes (\cref{fig:smn_results}d), MapMT improves MapTRv2 by up to 92\% relative with 2.5\% labeled data.
It matches the fully supervised model with 50\% and even exceeds it for pedestrian crossings (see supplementary material).
Since the baseline improves more slowly with more labels than on Argoverse~2, the label efficiency gain is higher, ranging from 1.8 to 2.4.

\subsection{Comparison with Semi-Supervised Methods}
\label{sec:eval_comparison}

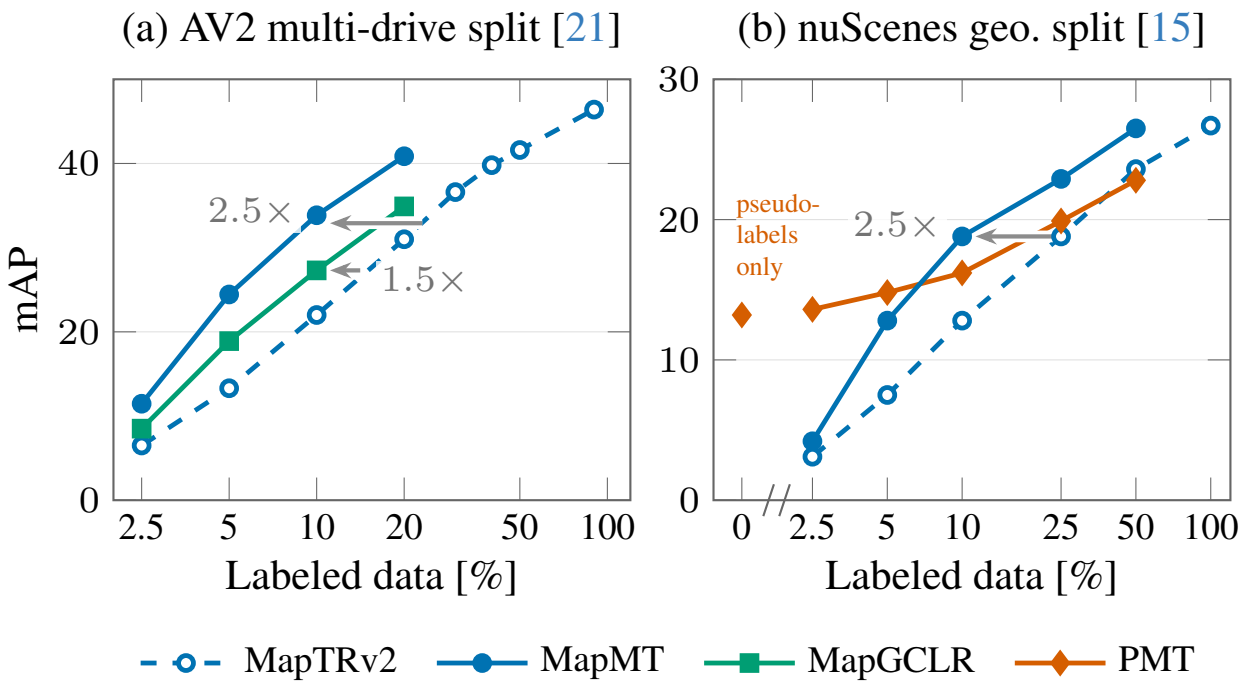
\begin{figure}[t]
  \centering
  \pgfplotsset{
    cmpaxis/.style={
      xmode=log, ymin=0,
      xlabel={Labeled data [\%]},
      label style={font=\footnotesize}, tick label style={font=\scriptsize},
      title style={font=\footnotesize, yshift=-4pt},
      xlabel style={yshift=3pt}, ylabel style={yshift=-3pt},
      xticklabel style={yshift=1pt}, yticklabel style={xshift=1pt},
      ymajorgrids, grid style={line width=0.2pt, draw=black!12},
      axis line style={draw=black!60}, tick style={draw=black!60},
      every axis plot/.append style={line width=0.9pt, mark size=1.4pt},
    },
    cmpsup/.style={dashed, mark options={solid, fill=white}},
    cmpMT/.style={color=bfBlue, mark=*},
    cmpGCLR/.style={color=bfGreen, mark=square*},
    cmpPMT/.style={color=bfVermillion, mark=diamond*, mark size=1.8pt},
    /tikz/effarrow/.style={-{Stealth[length=4pt]}, line width=0.8pt, draw=black!45,
      shorten <=1.5pt, shorten >=2.5pt,
      preaction={draw=white, line width=2.2pt, -{Stealth[length=5pt]}}},
    /tikz/efflabel/.style={font=\scriptsize, text=black!55, inner sep=1pt, fill=white,
      fill opacity=0.8, text opacity=1},
  }
  \begin{tikzpicture}
    \begin{groupplot}[group style={group size=2 by 1, horizontal sep=0.55cm},
      cmpaxis, width=0.6\columnwidth, height=0.25\textwidth]
    \nextgroupplot[title={(a) AV2 multi-drive split~\citep{merkert_mapgclr_2026}}, ylabel={mAP},
      xmin=2, xmax=120, ymax=50,
      xtick={2.5,5,10,20,50,100}, xticklabels={2.5,5,10,20,50,100},
      legend style={font=\scriptsize, draw=none, fill=none,
        /tikz/every even column/.append style={column sep=5pt}},
      legend cell align=left, legend columns=4, legend to name=cmpLegend]
      \addlegendimage{cmpMT, cmpsup}\addlegendentry{MapTRv2}
      \addlegendimage{cmpMT}\addlegendentry{MapMT}
      \addlegendimage{cmpGCLR}\addlegendentry{MapGCLR}
      \addlegendimage{cmpPMT}\addlegendentry{PMT}
      \addplot[cmpMT, cmpsup] coordinates {(2.5,6.5) (5,13.3) (10,22.0) (20,31.0) (30,36.6) (40,39.8) (50,41.6) (90,46.4)};
      \addplot[cmpGCLR] coordinates {(2.5,8.5) (5,18.9) (10,27.3) (20,34.9)};
      \addplot[cmpMT] coordinates {(2.5,11.46) (5,24.44) (10,33.85) (20,40.86)};
      \draw[effarrow, yshift=-1.5pt] (axis cs:24.58,33.85) -- (axis cs:10,33.85)
        node[efflabel, anchor=east, xshift=-2.5pt, yshift=2pt] {$2.5\times$};
      \draw[effarrow] (axis cs:15.04,27.3) -- (axis cs:10,27.3)
        node[efflabel, pos=0, anchor=west, xshift=1pt, yshift=-2pt] {$1.5\times$};
    \nextgroupplot[title={(b) nuScenes geo.\ split~\citep{Lilja_geosplit_2024}},
      xmin=1, xmax=120, ymax=30,
      xtick={1.3,2.5,5,10,25,50,100}, xticklabels={0,2.5,5,10,25,50,100},
      extra description/.code={
        \draw[black!60] ([xshift=-2pt,yshift=-3pt]axis cs:1.75,0) -- ++(2pt,6pt)
                        ([xshift=1pt,yshift=-3pt]axis cs:1.75,0) -- ++(2pt,6pt);}]
      \addplot[cmpMT, cmpsup] coordinates {(2.5,3.1) (5,7.5) (10,12.8) (25,18.8) (50,23.6) (100,26.7)};
      \addplot[cmpPMT] coordinates {(2.5,13.6) (5,14.8) (10,16.2) (25,19.9) (50,22.8)};
      \addplot[cmpPMT, only marks] coordinates {(1.3,13.2)};
      \node[font=\tiny, text=bfVermillion, align=left, anchor=south west, inner sep=1pt, xshift=2.5pt, yshift=1.5pt]
        at (axis cs:1.03,14.6) {pseudo-\\labels\\only};
      \addplot[cmpMT] coordinates {(2.5,4.2) (5,12.8) (10,18.8) (25,22.9) (50,26.5)};
      \draw[effarrow] (axis cs:25,18.8) -- (axis cs:10,18.8)
        node[efflabel, anchor=east, xshift=-2.5pt, yshift=2pt] {$2.5\times$};
    \end{groupplot}
    \path (group c1r1.south west) -- (group c2r1.south east) coordinate[pos=0.5] (cmpLegMid);
    \node[anchor=north, inner sep=0pt, yshift=-2pt] at (cmpLegMid |- group c1r1.outer south) {\ref*{cmpLegend}};
  \end{tikzpicture}
  \caption{Comparison with semi-supervised methods for MapTRv2~\citep{liao_maptrv2_2024}.
  (a) MapGCLR with baseline and MapGCLR results taken from~\citep{merkert_mapgclr_2026}.
  (b) PseudoMapTrainer (PMT)~\citep{lowens_pseudomaptrainer_2025} on the nuScenes geographical split~\citep{Lilja_geosplit_2024}, with PMT taken from its paper.
  PMT at 0\% uses only derived pseudo-labels from a reconstruction with LiDAR and a segmentation model. MapMT is shown with its full schedule (PMT sample count in supplementary material). Arrows: label efficiency at 10\% labeled data.}
  \label{fig:comparison}
\end{figure}

\begin{table}[t]
  \centering
  \caption{Comparison with MapGCLR~\citep{merkert_mapgclr_2026} on the multi-drive split for different fractions of labeled data.
  $\Delta_\text{abs}$ and $\Delta_\text{rel}$ give the absolute and relative mAP gain over MapTRv2 trained on the same amount of labeled data only.
  Best results per data fraction in \textbf{bold}.}
  \label{tab:comparison_mapgclr}
  \setlength{\tabcolsep}{3pt}
  \footnotesize
  \begin{adjustbox}{max width=\columnwidth}
  \begin{tabular}{cl rrrrr r rr}
    \toprule
    Sup.\ Data & Method & AP$_\text{dsh}$ & AP$_\text{sol}$ & AP$_\text{bou}$ & AP$_\text{cen}$ & AP$_\text{ped}$ & mAP & $\Delta_\text{abs}$ & $\Delta_\text{rel}$ \\
    \midrule
    \multirow{3}{*}{2.5\%}
      & MapTRv2          & 4.3 & 5.0 & 9.6 & 11.9 & 1.5 & 6.5 & & \\
      & MapGCLR         & \textbf{5.2} & 6.7 & 12.2 & 17.0 & 1.6 & 8.5 & +2.0 & +31\% \\
      & \textbf{MapMT}     & 3.6 & \textbf{11.4} & \textbf{19.1} & \textbf{19.9} & \textbf{3.3} & \textbf{11.5} & \textbf{+5.0} & \textbf{+76\%} \\
    \midrule
    \multirow{3}{*}{5\%}
      & MapTRv2          & 10.3 & 9.5 & 20.5 & 19.1 & 7.3 & 13.3 & & \\
      & MapGCLR         & 15.4 & 18.7 & 24.8 & 25.4 & 9.9 & 18.9 & +5.6 & +42\% \\
      & \textbf{MapMT}     & \textbf{21.6} & \textbf{24.7} & \textbf{32.2} & \textbf{29.7} & \textbf{14.0} & \textbf{24.4} & \textbf{+11.1} & \textbf{+84\%} \\
    \midrule
    \multirow{3}{*}{10\%}
      & MapTRv2          & 17.6 & 20.9 & 31.9 & 27.1 & 12.4 & 22.0 & & \\
      & MapGCLR         & 20.8 & 30.5 & 34.5 & 32.4 & 18.2 & 27.3 & +5.3 & +24\% \\
      & \textbf{MapMT}     & \textbf{30.0} & \textbf{37.3} & \textbf{39.0} & \textbf{36.9} & \textbf{26.1} & \textbf{33.9} & \textbf{+11.9} & \textbf{+54\%} \\
    \midrule
    \multirow{3}{*}{20\%}
      & MapTRv2          & 27.2 & 32.1 & 38.9 & 34.7 & 22.3 & 31.0 & & \\
      & MapGCLR         & 31.2 & 38.8 & 39.9 & 37.5 & 26.9 & 34.9 & +3.9 & +13\% \\
      & \textbf{MapMT}     & \textbf{39.0} & \textbf{45.1} & \textbf{45.1} & \textbf{41.1} & \textbf{34.0} & \textbf{40.9} & \textbf{+9.9} & \textbf{+32\%} \\
    \midrule
    30\% & MapTRv2       & 34.3 & 39.8 & 41.7 & 38.7 & 28.7 & 36.6 & & \\
    40\% & MapTRv2       & 37.8 & 43.7 & 43.9 & 41.2 & 32.7 & 39.8 & & \\
    \bottomrule
  \end{tabular}
  \end{adjustbox}
\end{table}

We compare MapMT with MapTRv2 to the results reported by MapGCLR, PseudoMapTrainer, and PseudoMapLabeler.

\paragraph{MapGCLR}
On the multi-drive split~\cite{merkert_mapgclr_2026}, MapMT improves the baseline by 5.0 to 11.9~mAP, about twice the gain of MapGCLR or more (\cref{tab:comparison_mapgclr}, \cref{fig:comparison}a).
Its label efficiency of 1.7 to 2.5 clearly surpasses the 1.2 to 1.6 of MapGCLR, although MapMT does not exploit the overlapping traversals in the unlabeled set.
The only regression occurs for dashed dividers with 2.5\% labeled data, while all other classes roughly double their AP.
We attribute this to the fixed confidence threshold, which few pseudo-labels of a class pass while the teacher detects it with low confidence.

\paragraph{PseudoMapTrainer}
On the nuScenes geographical split~\cite{Lilja_geosplit_2024}, we compare MapMT to PseudoMapTrainer (PMT)~\cite{lowens_pseudomaptrainer_2025} both with at most the number of samples seen by PMT and with its full training budget (\cref{fig:comparison}b, see supplementary material).
The two methods cover complementary regimes.
PMT derives its pseudo-labels from LiDAR and a segmentation model trained on Mapillary Vistas and reaches 13.2~mAP without any map annotations.
It is therefore better with 2.5\% and 5\% labeled data, where our supervised baseline reaches only 3.1 and 7.5~mAP and MapMT 4.2 and 12.8~mAP.
With 10\% and above, MapMT is better, by 0.7 to 1.7~mAP within the PMT sample budget and by 2.6 to 3.7~mAP with its full training budget.

\paragraph{PseudoMapLabeler}
PseudoMapLabeler~\cite{tsuchiya_pseudomaplabeler_2026} reports 20.1~mAP with confidence filtering and 21.5~mAP with additional spatial clipping, using 16.5\% labeled data on the nuScenes StreamMapNet split and a MapTR~\cite{MapTR} student.
Interpolated to the same fraction, MapMT reaches 22.8~mAP, a gain of 5.5~mAP over our baseline.
It thus achieves a comparable gain without a stronger temporal teacher or offline pseudo-label refinement.

\subsection{Ablation Study}
\label{sec:eval_ablation}

\begin{table}[t]
  \centering
  \caption{Leave-one-out ablation of MapMT on the multi-drive split with 10\% labeled data.
  Each row removes one component, except the last, which adds an auxiliary segmentation loss.
  $\Delta_\text{abs}$ and $\Delta_\text{rel}$: absolute and relative mAP change \wrt the full configuration.
  \textcolor{red}{Red}: AP drops at least 1.5\,AP, bold: large mAP drops.}
  \label{tab:ablation}
  \setlength{\aboverulesep}{0pt}\setlength{\belowrulesep}{0pt}\renewcommand{\arraystretch}{1.15}
  \setlength{\tabcolsep}{2.5pt}
  \footnotesize
  \begin{adjustbox}{max width=\columnwidth}
  \begin{tabular}{l rrrrr r@{\hspace{5pt}}|rr}
    \toprule
    Configuration & AP$_\text{dsh}$ & AP$_\text{sol}$ & AP$_\text{bou}$ & AP$_\text{cen}$ & AP$_\text{ped}$ & mAP & $\Delta_\text{abs}$ & $\Delta_\text{rel}$ \\
    \midrule
    MapMT (full)            & 30.0 & 37.3 & 39.0 & 36.9 & 26.1 & 33.9 & -- & -- \\
    MapTRv2 (baseline)      & 17.6  & 20.9  & 31.9  & 27.1  & 12.4  & 22.0  & \textbf{\textcolor{red}{$-$11.9}} & \textbf{\textcolor{red}{$-$35.0\%}} \\
    \midrule
    w/o BEV cutout          & \textcolor{red}{27.3} & \textcolor{red}{35.6} & 39.4 & \textcolor{red}{35.2} & \textcolor{red}{24.2} & 32.3 & \textbf{\textcolor{red}{$-$1.6}} & \textbf{\textcolor{red}{$-$4.5\%}} \\
    w/o GridMask            & 29.8 & 36.0 & 39.4 & 35.8 & \textcolor{red}{24.2} & 33.0 & \textbf{\textcolor{red}{$-$0.9}} & \textbf{\textcolor{red}{$-$2.4\%}} \\
    w/o BEV consistency     & \textcolor{red}{27.9} & 37.3 & 39.3 & 37.2 & 25.5 & 33.4 & $-$0.5 & $-$1.2\% \\
    w/o Chamfer-distance NMS & 29.7 & 36.0 & 39.2 & 37.0 & 25.5 & 33.5 & $-$0.4 & $-$1.1\% \\
    w/o photometric aug.    & 29.9 & 37.3 & 39.7 & 36.2 & 25.4 & 33.7 & $-$0.2 & $-$0.4\% \\
    w/ aux.\ segmentation   & 29.8 & 36.7 & 39.5 & 36.3 & 26.1 & 33.7 & $-$0.2 & $-$0.5\% \\
    \bottomrule
  \end{tabular}
  \end{adjustbox}
\end{table}

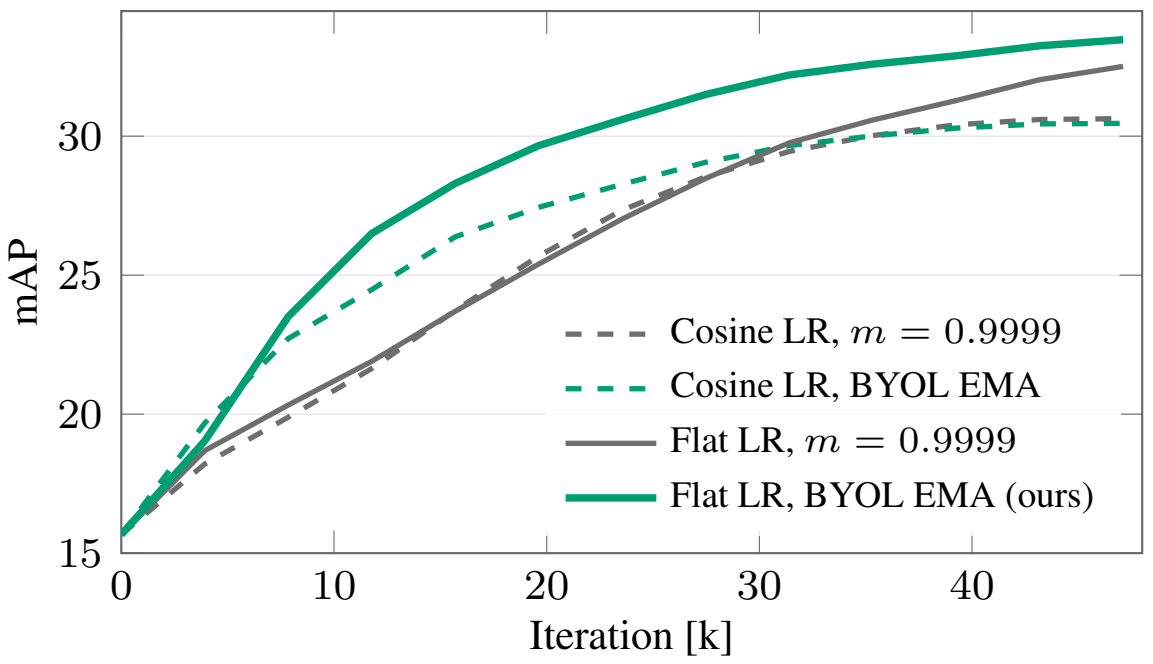
\begin{figure}[t]
  \centering
  \begin{tikzpicture}
    \begin{axis}[
      width=\columnwidth, height=0.62\columnwidth,
      xmin=0, xmax=48,
      ymin=15, ymax=34.5,
      xtick={0,10,20,30,40},
      xlabel={Iteration [k]}, ylabel={mAP},
      label style={font=\footnotesize},
      tick label style={font=\footnotesize},
      xlabel style={yshift=3pt}, ylabel style={yshift=-3pt},
      ymajorgrids, grid style={line width=0.2pt, draw=black!12},
      axis line style={draw=black!60}, tick style={draw=black!60},
      every axis plot/.append style={line width=1pt, mark=none},
      legend style={font=\scriptsize, draw=none, fill=white, fill opacity=0.85,
        text opacity=1, at={(0.98,0.03)}, anchor=south east},
      legend cell align=left,
    ]
      \addplot[bfGrey, dashed, line width=1pt] table[x expr=\thisrowno{0}/1000, y index=1] {
        0 15.67
        3.925e3 18.21
        7.850e3 19.89
        11.775e3 21.64
        15.700e3 23.73
        19.625e3 25.69
        23.550e3 27.34
        27.475e3 28.54
        31.400e3 29.45
        35.325e3 30.02
        39.250e3 30.41
        43.175e3 30.60
        47.100e3 30.63
      };
      \addlegendentry{Cosine LR, $m=0.9999$}
      \addplot[bfGreen, dashed, line width=1pt] table[x expr=\thisrowno{0}/1000, y index=1] {
        0 15.67
        3.925e3 19.68
        7.850e3 22.72
        11.775e3 24.48
        15.700e3 26.38
        19.625e3 27.44
        23.550e3 28.27
        27.475e3 29.06
        31.400e3 29.66
        35.325e3 30.01
        39.250e3 30.29
        43.175e3 30.44
        47.100e3 30.46
      };
      \addlegendentry{Cosine LR, BYOL EMA}
      \addplot[bfGrey, line width=1pt] table[x expr=\thisrowno{0}/1000, y index=1] {
        0 15.67
        3.925e3 18.69
        7.850e3 20.33
        11.775e3 21.90
        15.700e3 23.70
        19.625e3 25.40
        23.550e3 27.02
        27.475e3 28.48
        31.400e3 29.76
        35.325e3 30.58
        39.250e3 31.28
        43.175e3 32.03
        47.100e3 32.51
      };
      \addlegendentry{Flat LR, $m=0.9999$}
      \addplot[bfGreen, line width=1.4pt] table[x expr=\thisrowno{0}/1000, y index=1] {
        0 15.67
        3.925e3 19.04
        7.850e3 23.51
        11.775e3 26.50
        15.700e3 28.30
        19.625e3 29.66
        23.550e3 30.60
        27.475e3 31.50
        31.400e3 32.20
        35.325e3 32.59
        39.250e3 32.89
        43.175e3 33.25
        47.100e3 33.47
      };
      \addlegendentry{Flat LR, BYOL EMA (ours)}
    \end{axis}
  \end{tikzpicture}
  \caption{Effect of the LR and EMA schedules on the multi-drive split with 10\% labeled data, without Chamfer-distance NMS.
  mAP of the EMA teacher during training, starting from the same supervised warm-up.
  Line style: LR schedule (dashed: cosine, solid: flat). Color: EMA schedule.}
  \label{fig:ema_schedule_main}
\end{figure}

\paragraph{Components}
We analyze the contribution of each component in a leave-one-out study, in which a component is removed only from the unlabeled student path while the labeled path remains unchanged.
As shown in~\cref{tab:ablation}, the masking augmentations BEV cutout ($-$1.6~mAP) and GridMask ($-$0.9~mAP) contribute most, as they simulate occlusions and force the student to infer masked regions from their context.
In addition, BEV cutout is the only augmentation applied directly in BEV space, whereas all other augmentations perturb the images and affect the BEV features only indirectly.
An auxiliary segmentation loss even slightly degrades performance, since its targets are rendered from the pseudo-labels and propagate their errors directly into the map encoder.
The BEV consistency loss and the Chamfer-distance NMS mainly benefit individual classes.
Without them, AP drops for dashed dividers ($-$2.1), presumably due to confusion with solid dividers, and for solid dividers ($-$1.3), whose long polylines are prone to near-duplicate predictions.

\paragraph{Training Schedule}
We further compare EMA momentum and learning rate schedules on the multi-drive split with 10\% labeled data and without Chamfer-distance NMS (\cref{fig:ema_schedule_main}, see supplementary material for fixed momenta).
With a cosine learning rate and a fixed momentum, no run exceeds 30.6~mAP at any point during training.
A fast teacher ($m=0.999$, horizon of 1k iterations) degrades in the second half of training, whereas a slow teacher ($m=0.9999$, horizon of 10k iterations) lags behind.
A BYOL-style EMA ramp improves the teacher early in training but does not exceed the fixed momentum at the end, since the cosine decay of the learning rate nearly freezes the student.
Combining the EMA ramp with a flat learning rate improves the final result by 2.8 points to 33.5~mAP.
The flat learning rate keeps the student moving until the end of training, while the growing EMA horizon stabilizes the teacher in the second half.

\subsection{Limitations}
\label{sec:eval_limitations}

MapMT requires a teacher to learn from, which leads to bootstrapping issues with very few labels.
In this regime, methods that import external knowledge, such as the segmentation model of PseudoMapTrainer, can complement MapMT.
Confidence filtering keeps or discards entire polylines, so partially correct elements are not exploited. Element-level clipping as in PseudoMapLabeler could recover them.
While inference remains unchanged, each labeled training sample is accompanied by five unlabeled samples and an additional teacher forward pass, which increases training cost.
Due to this cost, all results are from a single training run, and the component ablation is conducted in a single setting. Differences below 0.5~mAP should be interpreted with care.
Finally, our unlabeled data stems from public map perception datasets, as large and diverse fleet data typically lacks the HD map annotations required for evaluation. Scaling MapMT to such data remains to be explored.

\section{Conclusion}
\label{sec:conclusion}

We presented MapMT, a general framework that transfers semi-supervised learning principles to vectorized online HD map construction, including Mean Teacher, BEV cutout, Chamfer-distance NMS, and a tailored training schedule.
Without architectural changes or map-specific supervision such as scene reconstruction or repeated traversals, MapMT consistently improves across architectures and datasets, reaching a label efficiency gain of up to 2.5, and outperforms specialized semi-supervised methods with 10\% labeled data and more.
Our ablations show that masking in image and BEV space and a training schedule tailored to the EMA teacher contribute most.
As a drop-in training framework that unlocks semi-supervised learning techniques for vectorized HD map construction and builds the foundation to scale with cheap and abundant sensor data instead of costly HD map annotations.

{
    \small
    \bibliographystyle{ieeenat_fullname}
    \bibliography{main}

@String(CVPR= {IEEE Conf. Comput. Vis. Pattern Recog.})

@String(ICCV= {Int. Conf. Comput. Vis.})

@String(ECCV= {Eur. Conf. Comput. Vis.})

@String(NIPS= {Adv. Neural Inform. Process. Syst.})

@String(AAAI = {AAAI})

@String(CVPRW= {IEEE Conf. Comput. Vis. Pattern Recog. Worksh.})

@String(CVPR  = {CVPR})

@String(ICCV  = {ICCV})

@String(ECCV  = {ECCV})

@String(NIPS  = {NeurIPS})

@String(CVPRW= {CVPRW})

@article{liao_maptrv2_2024,
  title={Maptrv2: An end-to-end framework for online vectorized hd map construction},
  author={Liao, Bencheng and Chen, Shaoyu and Zhang, Yunchi and Jiang, Bo and Zhang, Qian and Liu, Wenyu and Huang, Chang and Wang, Xinggang},
  journal={International Journal of Computer Vision},
  pages={1--23},
  year={2024},
  publisher={Springer}
}

@inproceedings{liu_mapqr_2024,
  title={Leveraging Enhanced Queries of Point Sets for Vectorized Map Construction},
  author={Liu, Zihao and Zhang, Xiaoyu and Liu, Guangwei and Zhao, Ji and Xu, Ningyi},
  booktitle={European Conference on Computer Vision},
  year={2024}
}

@InProceedings{yuan_streammapnet_2024,
    author    = {Yuan, Tianyuan and Liu, Yicheng and Wang, Yue and Wang, Yilun and Zhao, Hang},
    title     = {StreamMapNet: Streaming Mapping Network for Vectorized Online HD Map Construction},
    booktitle = {Proceedings of the IEEE/CVF Winter Conference on Applications of Computer Vision (WACV)},
    month     = {January},
    year      = {2024},
    pages     = {7356-7365}
}

@inproceedings{qiu_mapgr_2026,
  title     = {Learning Global Representation from Queries for Vectorized {HD} Map Construction},
  author    = {Qiu, Shoumeng and Li, Xinrun and Long, Yang and Xue, Xiangyang and Ojha, Varun and Pu, Jian},
  booktitle = {International Conference on Machine Learning (ICML)},
  year      = {2026}
}

@InProceedings{chen_maptracker_2024,
author="Chen, Jiacheng
and Wu, Yuefan
and Tan, Jiaqi
and Ma, Hang
and Furukawa, Yasutaka",
editor="Leonardis, Ale{\v{s}}
and Ricci, Elisa
and Roth, Stefan
and Russakovsky, Olga
and Sattler, Torsten
and Varol, G{\"u}l",
title="MapTracker: Tracking with Strided Memory Fusion for Consistent Vector HD Mapping",
booktitle="Computer Vision -- ECCV 2024",
year="2025",
publisher="Springer Nature Switzerland",
address="Cham",
pages="90--107",
isbn="978-3-031-72658-3"
}

@inproceedings{li_amap_2025,
  title={AMap: Distilling Future Priors for Ahead-Aware Online HD Map Construction},
  author={Rui-Kai Li and Xin-Run Li and Mengwei Xie and Shan Hao and Shoumeng Qiu and Xin-Yuan Chang and Yi-Zhe Fan and Feng Xiong and Han Jiang and Yi-Long Ren and Hai-Yang Yu and Mu Xu and Yang Long and Varun Kumar Ojha and Zhi-Yong Cui},
  booktitle={Computer Vision and Pattern Recognition},
  year={2025},
  url={https://api.semanticscholar.org/CorpusID:284077411}
}

@inproceedings{immel_sdtagnet_2025,
 author = {Immel, Fabian and Pauls, Jan-Hendrik and Schwarzkopf, Richard and Bieder, Frank and Merkert, Jonas and Stiller, Christoph},
 booktitle = {Advances in Neural Information Processing Systems},
 doi = {10.52202/085713-1013},
 editor = {D. Belgrave and C. Zhang and H. Lin and R. Pascanu and P. Koniusz and M. Ghassemi and N. Chen},
 pages = {30175--30201},
 publisher = {Curran Associates, Inc.},
 title = {SDTagNet: Leveraging Text-Annotated Navigation Maps for Online HD Map Construction},
 url = {https://proceedings.neurips.cc/paper_files/paper/2025/file/2b3dd4ff044c3e1e0bbc485acd8a3229-Paper-Conference.pdf},
 volume = {38, Main Conference},
 year = {2025}
}

@article{Zeng_priordrive_2026, title={PriorDrive: Enhancing Online HD Mapping with Unified Vector Priors}, volume={40}, url={https://ojs.aaai.org/index.php/AAAI/article/view/38223}, DOI={10.1609/aaai.v40i15.38223}, abstractNote={High-Definition Maps (HD maps) are essential for the precise navigation and decision-making of autonomous vehicles, yet their creation and upkeep present significant cost and timeliness challenges. The online construction of HD maps using on-board sensors has emerged as a promising solution; however, these methods can be impeded by incomplete data due to occlusions and inclement weather, while their performance in distant regions remains unsatisfying. This paper proposes PriorDrive to address these limitations by directly harnessing the power of various vectorized prior maps, significantly enhancing the robustness and accuracy of online HD map construction.
Our approach integrates a variety of prior maps uniformly, such as OpenStreetMap’s Standard Definition Maps (SD maps), outdated HD maps from vendors, and locally constructed maps from historical vehicle data. To effectively integrate such prior information into online mapping models, we introduce a Hybrid Prior Representation (HPQuery) that standardizes the representation of diverse map elements.
We further propose a Unified Vector Encoder (UVE), which employs fused prior embedding and a dual encoding mechanism to encode vector data. To improve the UVE’s generalizability and performance, we propose a segment-level and point-level pre-training strategy that enables the UVE to learn the prior distribution of vector data.
Through extensive testing on the nuScenes, Argoverse 2 and OpenLane-V2, we demonstrate that PriorDrive is highly compatible with various online mapping models and substantially improves map prediction capabilities. The integration of prior maps through PriorDrive offers a robust solution to the challenges of single-perception data, paving the way for more reliable autonomous driving.}, number={15}, journal={Proceedings of the AAAI Conference on Artificial Intelligence}, author={Zeng, Shuang and Chang, Xinyuan and Liu, Xinran and Yuan, Yujian and Liang, Shiyi and Pan, Zheng and Xu, Mu and Wei, Xing}, year={2026}, month={Mar.}, pages={12313–12321} }

@inproceedings{tarvainen_meanteacher_2017,
author = {Tarvainen, Antti and Valpola, Harri},
title = {Mean teachers are better role models: Weight-averaged consistency targets improve semi-supervised deep learning results},
year = {2017},
isbn = {9781510860964},
publisher = {Curran Associates Inc.},
address = {Red Hook, NY, USA},
booktitle = {Proceedings of the 31st International Conference on Neural Information Processing Systems},
pages = {1195–1204},
numpages = {10},
location = {Long Beach, California, USA},
series = {NIPS'17}
}

@INPROCEEDINGS{lowens_pseudomaptrainer_2025,
  author={Löwens, Christian and Funke, Thorben and Xie, Jingchao and Condurache, Alexandru Paul},
  booktitle={2025 IEEE/CVF International Conference on Computer Vision (ICCV)}, 
  title={PseudoMapTrainer: Learning Online Mapping without HD Maps}, 
  year={2025},
  volume={},
  number={},
  pages={5263-5272},
  doi={10.1109/ICCV51701.2025.00500}}

@article{tsuchiya_pseudomaplabeler_2026,
      title={{PseudoMapLabeler}: Confidence-Aware Pseudo-Label Generation for Semi-Supervised Online Mapping},
      author={Chikao Tsuchiya and Dhaval Bhanderi and David Ilstrup and Hsinmin Cheng and Christopher Ostafew},
      journal={arXiv preprint arXiv:2608.12600},
      year={2026},
      eprint={2608.12600},
      archivePrefix={arXiv},
      primaryClass={cs.CV},
      url={https://arxiv.org/abs/2608.12600}, 
}

@INPROCEEDINGS{lilja_semisupervisedmapping_2025,
  author={Lilja, Adam and Wallin, Erik and Fu, Junsheng and Hammarstrand, Lars},
  booktitle={2025 IEEE/CVF Conference on Computer Vision and Pattern Recognition Workshops (CVPRW)}, 
  title={Exploring Semi-Supervised Learning for Online Mapping}, 
  year={2025},
  volume={},
  number={},
  pages={2468-2478},
  doi={10.1109/CVPRW67362.2025.00233}}

@article{merkert_mapgclr_2026,
      title={{MapGCLR}: Geospatial Contrastive Learning of Representations for Online Vectorized {HD} Map Construction},
      author={Jonas Merkert and Alexander Blumberg and Jan-Hendrik Pauls and Christoph Stiller},
      journal={arXiv preprint arXiv:2603.10688},
      year={2026},
      eprint={2603.10688},
      archivePrefix={arXiv},
      primaryClass={cs.RO},
      url={https://arxiv.org/abs/2603.10688}, 
}

@article{lyu_maprf_2026,
      title={{MapRF}: Weakly Supervised Online {HD} Map Construction via {NeRF}-Guided Self-Training},
      author={Hongyu Lyu and Thomas Monninger and Julie Stephany Berrio Perez and Mao Shan and Zhenxing Ming and Stewart Worrall},
      journal={arXiv preprint arXiv:2511.19527},
      year={2026},
      eprint={2511.19527},
      archivePrefix={arXiv},
      primaryClass={cs.CV},
      url={https://arxiv.org/abs/2511.19527}, 
}

@INPROCEEDINGS{zhao_sess_2020,
  author={Zhao, Na and Chua, Tat-Seng and Lee, Gim Hee},
  booktitle={2020 IEEE/CVF Conference on Computer Vision and Pattern Recognition (CVPR)}, 
  title={SESS: Self-Ensembling Semi-Supervised 3D Object Detection}, 
  year={2020},
  volume={},
  number={},
  pages={11076-11084},
  doi={10.1109/CVPR42600.2020.01109}}

@inproceedings{zhang_semidetr_2023,
  title={Semi-DETR: Semi-Supervised Object Detection With Detection Transformers},
  author={Zhang, Jiacheng and Lin, Xiangru and Zhang, Wei and Wang, Kuo and Tan, Xiao and Han, Junyu and Ding, Errui and Wang, Jingdong and Li, Guanbin},
  booktitle={Proceedings of the IEEE/CVF Conference on Computer Vision and Pattern Recognition},
  pages={23809--23818},
  year={2023}
}

@inproceedings{wilson_argoverse2_2021,
  title={Argoverse 2: Next Generation Datasets for Self-Driving Perception and Forecasting},
  author={Wilson, Benjamin and Qi, William and Agarwal, Tanmay and Lambert, John and Singh, Jagjeet and Khandelwal, Siddhesh and Pan, Bowen and Kumar, Ratnesh and Hartnett, Andrew and Pontes, Jhony Kaesemodel and Ramanan, Deva and Carr, Peter and Hays, James},
  booktitle={Proceedings of the Neural Information Processing Systems Track on Datasets and Benchmarks},
  year={2021}
}

@inproceedings{caesar_nuscenes_2020,
  title={nuScenes: A Multimodal Dataset for Autonomous Driving},
  author={Caesar, Holger and Bankiti, Varun and Lang, Alex H. and Vora, Sourabh and Liong, Venice Erin and Xu, Qiang and Krishnan, Anush and Pan, Yu and Baldan, Giancarlo and Beijbom, Oscar},
  booktitle={Proceedings of the IEEE/CVF Conference on Computer Vision and Pattern Recognition},
  pages={11621--11631},
  year={2020}
}

@article{li2022bevformer,
  title={BEVFormer: Learning Bird’s-Eye-View Representation from Multi-Camera Images via Spatiotemporal Transformers},
  author={Li, Zhiqi and Wang, Wenhai and Li, Hongyang and Xie, Enze and Sima, Chonghao and Lu, Tong and Qiao, Yu and Dai, Jifeng},
  journal={arXiv preprint arXiv:2203.17270},
  year={2022}
}

@InProceedings{Xu_2021_softteacher,
    author    = {Xu, Mengde and Zhang, Zheng and Hu, Han and Wang, Jianfeng and Wang, Lijuan and Wei, Fangyun and Bai, Xiang and Liu, Zicheng},
    title     = {End-to-End Semi-Supervised Object Detection With Soft Teacher},
    booktitle = {Proceedings of the IEEE/CVF International Conference on Computer Vision (ICCV)},
    month     = {October},
    year      = {2021},
    pages     = {3060-3069}
}

@inproceedings{fixmatch_kihyuk_2020,
author = {Sohn, Kihyuk and Berthelot, David and Li, Chun-Liang and Zhang, Zizhao and Carlini, Nicholas and Cubuk, Ekin D. and Kurakin, Alex and Zhang, Han and Raffel, Colin},
title = {FixMatch: simplifying semi-supervised learning with consistency and confidence},
year = {2020},
isbn = {9781713829546},
publisher = {Curran Associates Inc.},
address = {Red Hook, NY, USA},
booktitle = {Proceedings of the 34th International Conference on Neural Information Processing Systems},
articleno = {51},
numpages = {13},
location = {Vancouver, BC, Canada},
series = {NIPS '20}
}

@INPROCEEDINGS{noisystudent_qizhe_2020,
  author={Xie, Qizhe and Luong, Minh-Thang and Hovy, Eduard and Le, Quoc V.},
  booktitle={2020 IEEE/CVF Conference on Computer Vision and Pattern Recognition (CVPR)}, 
  title={Self-Training With Noisy Student Improves ImageNet Classification}, 
  year={2020},
  volume={},
  number={},
  pages={10684-10695},
  doi={10.1109/CVPR42600.2020.01070}}

@inproceedings{Grill_BYOL_2020,
author = {Grill, Jean-Bastien and Strub, Florian and Altch{\'e}, Florent and Tallec, Corentin and Richemond, Pierre H. and Buchatskaya, Elena and Doersch, Carl and Pires, Bernardo Avila and Guo, Zhaohan Daniel and Azar, Mohammad Gheshlaghi and Piot, Bilal and Kavukcuoglu, Koray and Munos, R{\'e}mi and Valko, Michal},
title = {Bootstrap your own latent a new approach to self-supervised learning},
year = {2020},
isbn = {9781713829546},
publisher = {Curran Associates Inc.},
address = {Red Hook, NY, USA},
booktitle = {Proceedings of the 34th International Conference on Neural Information Processing Systems},
articleno = {1786},
numpages = {14},
location = {Vancouver, BC, Canada},
series = {NIPS '20}
}

@INPROCEEDINGS{Lilja_geosplit_2024,
  author={Lilja, Adam and Fu, Junsheng and Stenborg, Erik and Hammarstrand, Lars},
  booktitle={2024 IEEE/CVF Conference on Computer Vision and Pattern Recognition (CVPR)}, 
  title={Localization is All You Evaluate: Data Leakage in Online Mapping Datasets and How to Fix it}, 
  year={2024},
  volume={},
  number={},
  pages={22150-22159},
  doi={10.1109/CVPR52733.2024.02091}}

@INPROCEEDINGS{He_Resnet_2016,
  author={He, Kaiming and Zhang, Xiangyu and Ren, Shaoqing and Sun, Jian},
  booktitle={2016 IEEE Conference on Computer Vision and Pattern Recognition (CVPR)}, 
  title={Deep Residual Learning for Image Recognition}, 
  year={2016},
  volume={},
  number={},
  pages={770-778},
  doi={10.1109/CVPR.2016.90}}

@inproceedings{philion2020lift,
    title={Lift, Splat, Shoot: Encoding Images From Arbitrary Camera Rigs by Implicitly Unprojecting to 3D},
    author={Jonah Philion and Sanja Fidler},
    booktitle={Proceedings of the European Conference on Computer Vision},
    year={2020},
}

@article{chen2024gridmaskdataaugmentation,
      title={{GridMask} Data Augmentation},
      author={Pengguang Chen and Shu Liu and Hengshuang Zhao and Xingquan Wang and Jiaya Jia},
      journal={arXiv preprint arXiv:2001.04086},
      year={2020},
      eprint={2001.04086},
      archivePrefix={arXiv},
      primaryClass={cs.CV},
      url={https://arxiv.org/abs/2001.04086}, 
}

@INPROCEEDINGS{liu_HSSDA_2023,
  author={Liu, Chuandong and Gao, Chenqiang and Liu, Fangcen and Li, Pengcheng and Meng, Deyu and Gao, Xinbo},
  booktitle={2023 IEEE/CVF Conference on Computer Vision and Pattern Recognition (CVPR)}, 
  title={Hierarchical Supervision and Shuffle Data Augmentation for 3D Semi-Supervised Object Detection}, 
  year={2023},
  volume={},
  number={},
  pages={23819-23828},
  doi={10.1109/CVPR52729.2023.02281}}

@INPROCEEDINGS{zhu_semibevseg_2024,
  author={Zhu, Junyu and Liu, Lina and Tang, Yu and Wen, Feng and Li, Wanlong and Liu, Yong},
  booktitle={2024 IEEE International Conference on Robotics and Automation (ICRA)}, 
  title={Semi-Supervised Learning for Visual Bird’s Eye View Semantic Segmentation}, 
  year={2024},
  volume={},
  number={},
  pages={9079-9085},
  doi={10.1109/ICRA57147.2024.10611420}}

@article{shi2024globalmapnet,
  title={GlobalMapNet: An Online Framework for Vectorized Global HD Map Construction},
  author={Shi, Anqi and Cai, Yuze and Chen, Xiangyu and Pu, Jian and Fu, Zeyu and Lu, Hong},
  journal={arXiv preprint arXiv:2409.10063},
  year={2024}
}

@article{Dong2026TopologyAwareLD,
  title={Topology-Aware Lane Detection with Relational Reasoning and Consistency Constraints},
  author={Dan-Yang Dong and Qi-Bo Zhang and Yi-Hui Zhan and Tian-Qing Su and Quan-Ke Su and Samuel S. Mao and Yu-Sheng Xiang},
  journal={Sensors (Basel, Switzerland)},
  year={2026},
  volume={26},
  url={https://api.semanticscholar.org/CorpusID:289956382}
}

@article{devries2017improvedregularizationconvolutionalneural,
      title={Improved Regularization of Convolutional Neural Networks with Cutout},
      author={Terrance DeVries and Graham W. Taylor},
      journal={arXiv preprint arXiv:1708.04552},
      year={2017},
      eprint={1708.04552},
      archivePrefix={arXiv},
      primaryClass={cs.CV},
      url={https://arxiv.org/abs/1708.04552}, 
}

@INPROCEEDINGS{ishikawa_pct_2024,
  author={Ishikawa, Haruya and Iida, Takumi and Konishi, Yoshinori and Aoki, Yoshimitsu},
  booktitle={2024 IEEE/RSJ International Conference on Intelligent Robots and Systems (IROS)}, 
  title={PCT: Perspective Cue Training Framework for Multi-Camera BEV Segmentation}, 
  year={2024},
  pages={13253-13260},
  doi={10.1109/IROS58592.2024.10801350}
  }

@INPROCEEDINGS{Caron_DINO_2021,
  author={Caron, Mathilde and Touvron, Hugo and Misra, Ishan and Jegou, Hervé and Mairal, Julien and Bojanowski, Piotr and Joulin, Armand},
  booktitle={2021 IEEE/CVF International Conference on Computer Vision (ICCV)}, 
  title={Emerging Properties in Self-Supervised Vision Transformers}, 
  year={2021},
  volume={},
  number={},
  pages={9630-9640},
  doi={10.1109/ICCV48922.2021.00951}}

@inproceedings{MapTR,
  title={MapTR: Structured Modeling and Learning for Online Vectorized HD Map Construction},
  author={Liao, Bencheng and Chen, Shaoyu and Wang, Xinggang and Cheng, Tianheng and Zhang, Qian and Liu, Wenyu and Huang, Chang},
  booktitle={International Conference on Learning Representations},
  year={2023}
}
}

\clearpage
\setcounter{page}{1}
\renewcommand{\thepage}{S\arabic{page}}
\maketitlesupplementary

\section{Hyperparameters}
\label{sec:suppl_hyper}

\paragraph{Loss Weights and Schedule}
We set the loss weights in~\cref{sec:method_objective} to $\lambda_s=1.0$, $\lambda_u^\text{end}=0.1$, and $\lambda_\text{bev}=10$.
Unless stated otherwise, $\lambda_u$ is ramped up over the first 2000 iterations.
The EMA momentum (\cref{sec:method_schedule}) increases from $m_\text{start}$ to $m_\text{end}$, where $m_\text{end}$ is chosen such that the final EMA horizon $1/(1-m_\text{end})$ equals 10\% of the training iterations.
The initial horizon is a quarter of the final one, \ie $1/(1-m_\text{start}) = 0.25/(1-m_\text{end})$.
The learning rate of $4.5\times10^{-4}$ stays constant and then decays with a cosine schedule over the final 10\% of the iterations.

\paragraph{Pseudo-Labels}
Following the standard post-processing of each detector (\cref{sec:method_pseudo_labels}), MapTRv2 and MapQR select the top-$K{=}50$ query-class pairs, whereas StreamMapNet assigns each query its highest-scoring class.
For confidence filtering, we evaluate thresholds between 0.1 and 0.5.
A low threshold admits uncertain teacher candidates as pseudo-labels, and the student learns to predict spurious polylines.
Conversely, a high threshold discards correct candidates, and the student queries that would match them are trained as background, which teaches the student to miss map elements.
We therefore choose $\tau=0.3$ as a trade-off between both effects.
For the class-wise Chamfer-distance NMS, we set $\delta=2.0$\,m, which corresponds to roughly half a lane width.
Dividers and centerlines of adjacent lanes are typically one lane width apart and are therefore retained, while mislocalized duplicates of the same element are suppressed.

\paragraph{Student Augmentations}
BEV cutout samples rectangular patches of $3\times6$\,m in the lateral and longitudinal directions until roughly 30\% of the BEV cells are masked, with overlapping cells counted only once.
This keeps the masked fraction constant, while overlapping patches produce varying mask shapes.
A patch spans $10\times20$ cells for MapTRv2 and MapQR with 0.3\,m cells and $5\times10$ cells for StreamMapNet with 0.6\,m cells.
GridMask~\cite{chen2024gridmaskdataaugmentation} is applied to the student view with a probability of 0.7.
It keeps horizontal and vertical grid lines whose width is half the grid period and zeroes the square cells between them.
The grid period is drawn uniformly between 2 pixels and the image height, and the grid is not rotated.
For photometric distortion, we widen the ranges of the supervised pipeline from brightness~$\pm32$, contrast and saturation~$[0.5, 1.5]$, and hue~$\pm18$ to $\pm48$, $[0.4, 1.6]$, and $\pm27$, respectively.

\section{Fixed EMA Momentum}
\label{sec:suppl_schedule}

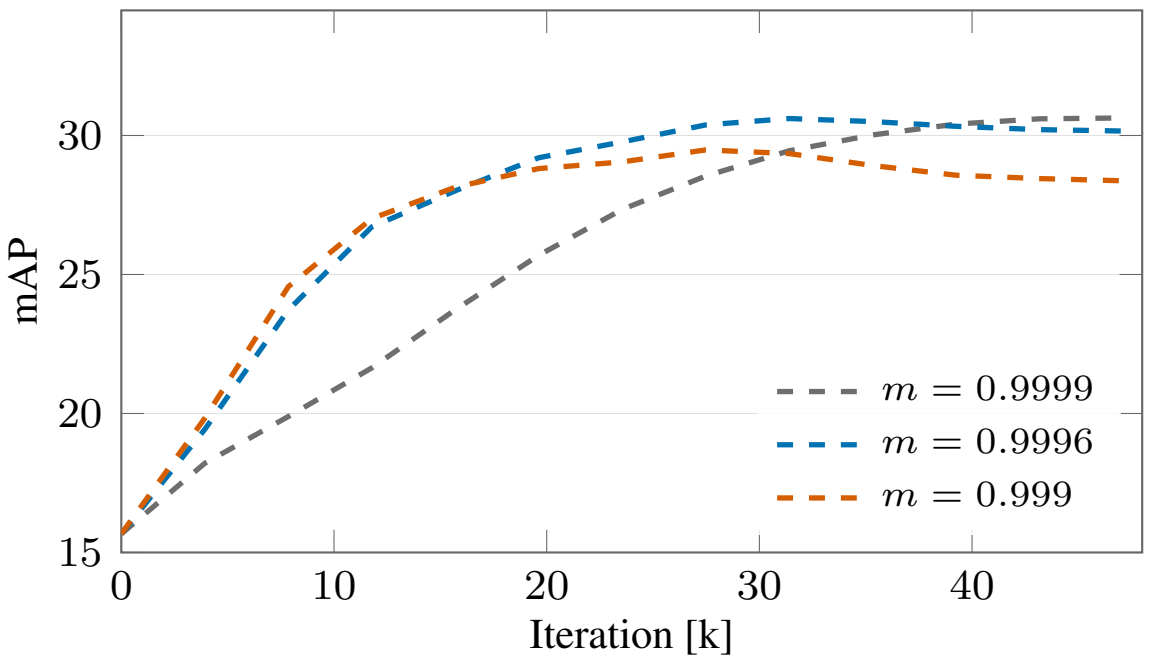
\begin{figure}[t]
  \centering
  \begin{tikzpicture}
    \begin{axis}[
      width=\columnwidth, height=0.62\columnwidth,
      xmin=0, xmax=48,
      ymin=15, ymax=34.5,
      xtick={0,10,20,30,40},
      xlabel={Iteration [k]}, ylabel={mAP},
      label style={font=\footnotesize},
      tick label style={font=\footnotesize},
      xlabel style={yshift=3pt}, ylabel style={yshift=-3pt},
      ymajorgrids, grid style={line width=0.2pt, draw=black!12},
      axis line style={draw=black!60}, tick style={draw=black!60},
      every axis plot/.append style={line width=1pt, mark=none},
      legend style={font=\scriptsize, draw=none, fill=white, fill opacity=0.85,
        text opacity=1, at={(0.98,0.03)}, anchor=south east},
      legend cell align=left,
    ]
      \addplot[bfGrey, dashed, line width=1pt] table[x expr=\thisrowno{0}/1000, y index=1] {
        0 15.67
        3.925e3 18.21
        7.850e3 19.89
        11.775e3 21.64
        15.700e3 23.73
        19.625e3 25.69
        23.550e3 27.34
        27.475e3 28.54
        31.400e3 29.45
        35.325e3 30.02
        39.250e3 30.41
        43.175e3 30.60
        47.100e3 30.63
      };
      \addlegendentry{$m=0.9999$}
      \addplot[bfBlue, dashed, line width=1pt] table[x expr=\thisrowno{0}/1000, y index=1] {
        0 15.67
        3.925e3 19.43
        7.850e3 23.72
        11.775e3 26.71
        15.700e3 28.01
        19.625e3 29.20
        23.550e3 29.77
        27.475e3 30.38
        31.400e3 30.61
        35.325e3 30.50
        39.250e3 30.33
        43.175e3 30.21
        47.100e3 30.16
      };
      \addlegendentry{$m=0.9996$}
      \addplot[bfVermillion, dashed, line width=1pt] table[x expr=\thisrowno{0}/1000, y index=1] {
        0 15.67
        3.925e3 19.83
        7.850e3 24.56
        11.775e3 27.01
        15.700e3 28.14
        19.625e3 28.81
        23.550e3 29.05
        27.475e3 29.48
        31.400e3 29.35
        35.325e3 28.92
        39.250e3 28.57
        43.175e3 28.45
        47.100e3 28.37
      };
      \addlegendentry{$m=0.999$}
    \end{axis}
  \end{tikzpicture}
  \caption{mAP of the EMA teacher with fixed momentum~$m$ and cosine LR on the multi-drive split with 10\% labeled data, without Chamfer-distance NMS.
  A fast teacher ($m=0.999$) improves quickly but degrades later, while a slow teacher ($m=0.9999$) catches up only at the end.}
  \label{fig:ema_schedule_fixed}
\end{figure}

\Cref{fig:ema_schedule_fixed} complements the schedule ablation in~\cref{fig:ema_schedule_main} with fixed EMA momenta $m \in \{0.999, 0.9996, 0.9999\}$, which correspond to EMA horizons of 1k, 2.5k, and 10k iterations.
A lower momentum lets the teacher follow the student closely, whereas a higher momentum averages the student weights over a longer window.
All runs start from the same supervised warm-up and use a cosine learning rate.
Apart from the schedule, they follow the configuration of the ``w/o Chamfer-distance NMS'' row in~\cref{tab:ablation}, \ie the multi-drive split with 10\% labeled data.

The fast teacher ($m=0.999$) improves fastest early in training, but saturates after roughly 20k iterations, peaks at 29.5~mAP, and then declines to 28.4~mAP.
The teacher with $m=0.9996$ shows the same behavior with a later and higher peak of 30.6~mAP.
We attribute this decline to confirmation bias: a teacher that closely follows the student also adopts its errors, which are then reinforced through the pseudo-labels.
In contrast, the slow teacher ($m=0.9999$) improves steadily, but lags behind the faster teachers for most of training and reaches 30.6~mAP only at the end.
These results motivate an increasing momentum, which provides a fast teacher early in training and a stable teacher later.
With a cosine learning rate, however, this EMA ramp does not exceed the slow teacher (30.5 \vs 30.6~mAP, \cref{fig:ema_schedule_main}) and improves the final result only in combination with a flat learning rate.

\section{Per-Class Results on the StreamMapNet Split}
\label{sec:suppl_smn}

\begin{table*}[t]
  \centering
  \caption{Per-class results on the StreamMapNet split~\citep{yuan_streammapnet_2024} of Argoverse~2~\citep{wilson_argoverse2_2021} and nuScenes~\citep{caesar_nuscenes_2020} for different fractions of labeled data (numerical results of \cref{fig:smn_results}).
  Baseline: the respective model trained on labeled data only with the same total batch size of 24 as MapMT.
  B4: training regime of MapMT with four labeled samples per iteration, but without unlabeled data (MapTRv2 on Argoverse~2 only).
  $\Delta_\text{abs}$: absolute gain of MapMT over the baseline, $\Delta_\text{rel}$: relative mAP gain. All gains are positive and shown in \textcolor{bfGreen}{green}.
  The mAP gains are computed before rounding and the per-class gains from the rounded values.
  Argoverse~2 classes: dashed divider, solid divider, boundary, centerline, pedestrian crossing. nuScenes classes: divider, pedestrian crossing, boundary.
  Best mAP per fraction of labeled data in \textbf{bold}.}
  \label{tab:smn_supp}
  \setlength{\tabcolsep}{1.5pt}
  \footnotesize
  \begin{tabular*}{\textwidth}{@{\extracolsep{\fill}}cl rrrrrr rrrrrr rrrrrr rrrr@{}}
    \toprule
    & & \multicolumn{18}{c}{Argoverse~2} & \multicolumn{4}{c}{nuScenes} \\
    \cmidrule(lr){3-20}\cmidrule(lr){21-24}
    & & \multicolumn{6}{c}{MapTRv2} & \multicolumn{6}{c}{MapQR} & \multicolumn{6}{c}{StreamMapNet} & \multicolumn{4}{c}{MapTRv2} \\
    \cmidrule(lr){3-8}\cmidrule(lr){9-14}\cmidrule(lr){15-20}\cmidrule(lr){21-24}
    \multicolumn{1}{c}{Data} & \multicolumn{1}{l}{Method} & dsh & sol & bou & cen & ped & mAP & dsh & sol & bou & cen & ped & mAP & dsh & sol & bou & cen & ped & mAP & div & ped & bou & mAP \\
    \midrule
    \multirow{5}{*}{2.5\%} & Baseline & 3.9 & 9.9 & 11.9 & 15.1 & 3.5 & 8.9 & 1.4 & 7.2 & 14.3 & 14.9 & 2.7 & 8.1 & 3.8 & 11.6 & 12.2 & 19.7 & 4.9 & 10.4 & 3.8 & 0.3 & 8.0 & 4.0 \\
     & B4 & 3.4 & 8.3 & 10.1 & 15.0 & 2.0 & 7.8 & -- & -- & -- & -- & -- & -- & -- & -- & -- & -- & -- & -- & -- & -- & -- & -- \\
     & MapMT & 6.7 & 14.3 & 25.0 & 21.1 & 8.5 & \textbf{15.1} & 1.9 & 8.0 & 21.5 & 20.1 & 5.3 & \textbf{11.4} & 6.9 & 17.0 & 21.4 & 26.6 & 11.5 & \textbf{16.7} & 8.1 & 2.1 & 13.0 & \textbf{7.7} \\
     & \textcolor{bfGreen}{$\Delta_\text{abs}$} & \textcolor{bfGreen}{2.8} & \textcolor{bfGreen}{4.4} & \textcolor{bfGreen}{13.1} & \textcolor{bfGreen}{6.0} & \textcolor{bfGreen}{5.0} & \textcolor{bfGreen}{6.3} & \textcolor{bfGreen}{0.5} & \textcolor{bfGreen}{0.8} & \textcolor{bfGreen}{7.2} & \textcolor{bfGreen}{5.2} & \textcolor{bfGreen}{2.6} & \textcolor{bfGreen}{3.3} & \textcolor{bfGreen}{3.1} & \textcolor{bfGreen}{5.4} & \textcolor{bfGreen}{9.2} & \textcolor{bfGreen}{6.9} & \textcolor{bfGreen}{6.6} & \textcolor{bfGreen}{6.2} & \textcolor{bfGreen}{4.3} & \textcolor{bfGreen}{1.8} & \textcolor{bfGreen}{5.0} & \textcolor{bfGreen}{3.7} \\
     & \textcolor{bfGreen}{$\Delta_\text{rel}$} &  &  &  &  &  & \textcolor{bfGreen}{71\%} &  &  &  &  &  & \textcolor{bfGreen}{40\%} &  &  &  &  &  & \textcolor{bfGreen}{60\%} &  &  &  & \textcolor{bfGreen}{92\%} \\
    \midrule
    \multirow{5}{*}{5\%} & Baseline & 7.6 & 17.3 & 24.7 & 21.7 & 9.3 & 16.1 & 3.2 & 11.2 & 26.7 & 21.3 & 7.3 & 14.0 & 7.0 & 19.5 & 24.0 & 27.8 & 14.2 & 18.5 & 6.5 & 2.4 & 16.7 & 8.5 \\
     & B4 & 5.9 & 16.6 & 24.1 & 21.0 & 7.2 & 15.0 & -- & -- & -- & -- & -- & -- & -- & -- & -- & -- & -- & -- & -- & -- & -- & -- \\
     & MapMT & 12.4 & 24.5 & 38.9 & 27.9 & 20.0 & \textbf{24.7} & 4.2 & 11.7 & 34.2 & 24.6 & 13.5 & \textbf{17.7} & 13.0 & 28.9 & 35.3 & 34.6 & 24.3 & \textbf{27.2} & 11.7 & 3.6 & 25.1 & \textbf{13.5} \\
     & \textcolor{bfGreen}{$\Delta_\text{abs}$} & \textcolor{bfGreen}{4.8} & \textcolor{bfGreen}{7.2} & \textcolor{bfGreen}{14.2} & \textcolor{bfGreen}{6.2} & \textcolor{bfGreen}{10.7} & \textcolor{bfGreen}{8.6} & \textcolor{bfGreen}{1.0} & \textcolor{bfGreen}{0.5} & \textcolor{bfGreen}{7.5} & \textcolor{bfGreen}{3.3} & \textcolor{bfGreen}{6.2} & \textcolor{bfGreen}{3.7} & \textcolor{bfGreen}{6.0} & \textcolor{bfGreen}{9.4} & \textcolor{bfGreen}{11.3} & \textcolor{bfGreen}{6.8} & \textcolor{bfGreen}{10.1} & \textcolor{bfGreen}{8.7} & \textcolor{bfGreen}{5.2} & \textcolor{bfGreen}{1.2} & \textcolor{bfGreen}{8.4} & \textcolor{bfGreen}{4.9} \\
     & \textcolor{bfGreen}{$\Delta_\text{rel}$} &  &  &  &  &  & \textcolor{bfGreen}{54\%} &  &  &  &  &  & \textcolor{bfGreen}{26\%} &  &  &  &  &  & \textcolor{bfGreen}{47\%} &  &  &  & \textcolor{bfGreen}{58\%} \\
    \midrule
    \multirow{5}{*}{10\%} & Baseline & 14.3 & 26.7 & 36.8 & 28.6 & 21.1 & 25.5 & 7.5 & 17.6 & 36.1 & 29.5 & 17.1 & 21.6 & 14.9 & 29.5 & 34.6 & 33.6 & 23.6 & 27.2 & 11.3 & 4.1 & 23.7 & 13.0 \\
     & B4 & 11.7 & 23.8 & 32.8 & 27.7 & 19.0 & 23.0 & -- & -- & -- & -- & -- & -- & -- & -- & -- & -- & -- & -- & -- & -- & -- & -- \\
     & MapMT & 18.6 & 31.9 & 46.8 & 34.2 & 34.4 & \textbf{33.2} & 12.5 & 23.2 & 43.3 & 33.5 & 27.2 & \textbf{27.9} & 23.6 & 38.9 & 44.4 & 38.3 & 34.4 & \textbf{35.9} & 17.9 & 6.2 & 33.3 & \textbf{19.1} \\
     & \textcolor{bfGreen}{$\Delta_\text{abs}$} & \textcolor{bfGreen}{4.3} & \textcolor{bfGreen}{5.2} & \textcolor{bfGreen}{10.0} & \textcolor{bfGreen}{5.6} & \textcolor{bfGreen}{13.3} & \textcolor{bfGreen}{7.7} & \textcolor{bfGreen}{5.0} & \textcolor{bfGreen}{5.6} & \textcolor{bfGreen}{7.2} & \textcolor{bfGreen}{4.0} & \textcolor{bfGreen}{10.1} & \textcolor{bfGreen}{6.4} & \textcolor{bfGreen}{8.7} & \textcolor{bfGreen}{9.4} & \textcolor{bfGreen}{9.8} & \textcolor{bfGreen}{4.7} & \textcolor{bfGreen}{10.8} & \textcolor{bfGreen}{8.7} & \textcolor{bfGreen}{6.6} & \textcolor{bfGreen}{2.1} & \textcolor{bfGreen}{9.6} & \textcolor{bfGreen}{6.1} \\
     & \textcolor{bfGreen}{$\Delta_\text{rel}$} &  &  &  &  &  & \textcolor{bfGreen}{30\%} &  &  &  &  &  & \textcolor{bfGreen}{29\%} &  &  &  &  &  & \textcolor{bfGreen}{32\%} &  &  &  & \textcolor{bfGreen}{47\%} \\
    \midrule
    \multirow{5}{*}{20\%} & Baseline & 20.9 & 34.0 & 45.4 & 35.1 & 30.0 & 33.1 & 17.1 & 28.9 & 42.9 & 33.9 & 28.5 & 30.2 & 26.8 & 40.6 & 45.4 & 41.1 & 36.2 & 38.0 & 17.9 & 7.8 & 31.3 & 19.0 \\
     & B4 & 19.1 & 32.5 & 44.2 & 34.6 & 27.7 & 31.6 & -- & -- & -- & -- & -- & -- & -- & -- & -- & -- & -- & -- & -- & -- & -- & -- \\
     & MapMT & 29.3 & 43.4 & 52.4 & 41.1 & 39.5 & \textbf{41.1} & 19.9 & 33.8 & 49.6 & 37.2 & 36.0 & \textbf{35.3} & 40.0 & 47.4 & 52.1 & 44.1 & 43.1 & \textbf{45.3} & 24.7 & 10.0 & 38.0 & \textbf{24.2} \\
     & \textcolor{bfGreen}{$\Delta_\text{abs}$} & \textcolor{bfGreen}{8.4} & \textcolor{bfGreen}{9.4} & \textcolor{bfGreen}{7.0} & \textcolor{bfGreen}{6.0} & \textcolor{bfGreen}{9.5} & \textcolor{bfGreen}{8.0} & \textcolor{bfGreen}{2.8} & \textcolor{bfGreen}{4.9} & \textcolor{bfGreen}{6.7} & \textcolor{bfGreen}{3.3} & \textcolor{bfGreen}{7.5} & \textcolor{bfGreen}{5.1} & \textcolor{bfGreen}{13.2} & \textcolor{bfGreen}{6.8} & \textcolor{bfGreen}{6.7} & \textcolor{bfGreen}{3.0} & \textcolor{bfGreen}{6.9} & \textcolor{bfGreen}{7.3} & \textcolor{bfGreen}{6.8} & \textcolor{bfGreen}{2.2} & \textcolor{bfGreen}{6.7} & \textcolor{bfGreen}{5.2} \\
     & \textcolor{bfGreen}{$\Delta_\text{rel}$} &  &  &  &  &  & \textcolor{bfGreen}{24\%} &  &  &  &  &  & \textcolor{bfGreen}{17\%} &  &  &  &  &  & \textcolor{bfGreen}{19\%} &  &  &  & \textcolor{bfGreen}{28\%} \\
    \midrule
    \multirow{5}{*}{50\%} & Baseline & 34.3 & 47.3 & 55.8 & 44.7 & 41.6 & 44.8 & 28.7 & 41.1 & 54.1 & 42.4 & 39.9 & 41.3 & 42.7 & 53.9 & 53.6 & 47.3 & 45.4 & 48.6 & 22.8 & 11.0 & 39.5 & 24.5 \\
     & B4 & 33.3 & 47.0 & 55.6 & 44.8 & 40.6 & 44.3 & -- & -- & -- & -- & -- & -- & -- & -- & -- & -- & -- & -- & -- & -- & -- & -- \\
     & MapMT & 42.2 & 53.8 & 57.7 & 48.7 & 47.4 & \textbf{49.9} & 32.9 & 46.3 & 57.5 & 44.9 & 46.3 & \textbf{45.6} & 46.6 & 57.4 & 56.0 & 50.6 & 50.7 & \textbf{52.2} & 27.1 & 15.6 & 43.3 & \textbf{28.7} \\
     & \textcolor{bfGreen}{$\Delta_\text{abs}$} & \textcolor{bfGreen}{7.9} & \textcolor{bfGreen}{6.5} & \textcolor{bfGreen}{1.9} & \textcolor{bfGreen}{4.0} & \textcolor{bfGreen}{5.8} & \textcolor{bfGreen}{5.2} & \textcolor{bfGreen}{4.2} & \textcolor{bfGreen}{5.2} & \textcolor{bfGreen}{3.4} & \textcolor{bfGreen}{2.5} & \textcolor{bfGreen}{6.4} & \textcolor{bfGreen}{4.3} & \textcolor{bfGreen}{3.9} & \textcolor{bfGreen}{3.5} & \textcolor{bfGreen}{2.4} & \textcolor{bfGreen}{3.3} & \textcolor{bfGreen}{5.3} & \textcolor{bfGreen}{3.7} & \textcolor{bfGreen}{4.3} & \textcolor{bfGreen}{4.6} & \textcolor{bfGreen}{3.8} & \textcolor{bfGreen}{4.2} \\
     & \textcolor{bfGreen}{$\Delta_\text{rel}$} &  &  &  &  &  & \textcolor{bfGreen}{12\%} &  &  &  &  &  & \textcolor{bfGreen}{11\%} &  &  &  &  &  & \textcolor{bfGreen}{8\%} &  &  &  & \textcolor{bfGreen}{17\%} \\
    \midrule
    100\% & Baseline & 41.0 & 55.4 & 59.9 & 49.8 & 49.0 & 51.0 & 36.5 & 48.6 & 60.1 & 47.7 & 48.1 & 48.2 & 50.8 & 57.5 & 60.0 & 51.1 & 53.3 & 54.5 & 28.0 & 13.7 & 44.4 & 28.7 \\
    \bottomrule
  \end{tabular*}
\end{table*}

\Cref{tab:smn_supp} lists the per-class results behind~\cref{fig:smn_results}.
MapMT improves every class for all architectures, datasets, and fractions of labeled data.
The absolute mAP gain peaks at 5\% to 10\% labeled data, where the teacher is accurate enough to provide reliable pseudo-labels while the baseline still leaves room for improvement.
With 2.5\% and 5\% labeled data, boundaries gain most in absolute terms for all architectures on Argoverse~2 and for MapTRv2 on nuScenes.
Up to 10\% labeled data, the boundary AP of MapTRv2 with MapMT on Argoverse~2 even reaches that of the baseline with twice the labels.
In relative terms, pedestrian crossings gain most on Argoverse~2 for all architectures with 2.5\% labeled data and for MapTRv2 and MapQR with 5\%, but start from a low AP.
On nuScenes, where the baseline detects few pedestrian crossings, they gain least in absolute terms up to 20\% labeled data (1.2 to 2.2~AP), although their increase from 0.3 to 2.1~AP with 2.5\% is the largest relative gain.
This suggests that a class benefits substantially only once the teacher detects it with sufficient confidence, as also observed for the dividers of MapQR with up to 5\% labeled data.
With more labels, the largest gains of MapTRv2 on Argoverse~2 shift toward dividers.
StreamMapNet gains most for dashed dividers with 20\% and for pedestrian crossings with 50\%.
With 50\% labeled data, MapMT even exceeds the fully supervised MapTRv2 for dashed dividers on Argoverse~2 and for pedestrian crossings on nuScenes.
On Argoverse~2, centerlines show the lowest or second-lowest relative gain for every architecture and fraction of labeled data, except for StreamMapNet with 50\%.
Unlike the other classes, they are neither painted on the road nor formed by physical structures and must be inferred from the road layout, so presumably photometric and masking perturbations provide a weaker training signal.

\paragraph{Effect of the Training Regime}
To separate the effect of the unlabeled data from that of the training regime, we additionally train a variant B4 of MapTRv2 on Argoverse~2.
B4 follows the training regime of MapMT, \ie the two-stage training, the same number of iterations, four labeled samples per iteration, the flat learning rate with EMA ramp, and evaluation of the EMA teacher, but omits the unlabeled data.
B4 is 0.5 to 2.5~mAP weaker than the baseline, with drops in every class except the centerline at 50\%, presumably because it sees six times fewer labeled samples per iteration.
Hence, the training regime alone does not explain the gains of MapMT, which stem from the unlabeled data.
Compared with B4, MapMT gains 5.6 to 10.2~mAP, so the reported gains over the baseline are conservative.

\section{Per-Class Results on the Geographical Split}
\label{sec:suppl_geo}

\begin{table*}[t]
   \centering
   \caption{Results of MapTRv2~\citep{liao_maptrv2_2024} trained on labeled data only, with PseudoMapTrainer (PMT)~\citep{lowens_pseudomaptrainer_2025}, and with MapMT on the nuScenes~\citep{caesar_nuscenes_2020} geographical split~\citep{Lilja_geosplit_2024} with three map classes for different fractions of labeled data.
   MapMT is either limited to the number of training samples seen by PMT or uses its full schedule (as in \cref{fig:comparison}b).
   $^\ast$Supervised MapTRv2 and PMT results from~\citep{lowens_pseudomaptrainer_2025} (mAP only).
   $\Delta_\text{abs}$ and $\Delta_\text{rel}$ give the absolute and relative mAP gain over our MapTRv2 baseline trained on the same amount of labeled data only.
   Our MapTRv2 and MapMT values are from the best validation checkpoint.
   Best mAP per data fraction in \textbf{bold}.}
   \label{tab:nuscenes_geolilja}
   \setlength{\tabcolsep}{3pt}
   \footnotesize
   \begin{adjustbox}{max width=\textwidth}
   \begin{tabular}{c rrrr rrrrrr rrrrrr rr}
     \toprule
     & \multicolumn{4}{c}{MapTRv2 (ours)} & \multicolumn{12}{c}{MapMT (ours)} & \multicolumn{2}{c}{PMT paper$^\ast$} \\
     \cmidrule(lr){2-5}\cmidrule(lr){6-17}\cmidrule(lr){18-19}
     & & & & & \multicolumn{6}{c}{PMT sample count} & \multicolumn{6}{c}{full schedule} & & \\
     \cmidrule(lr){6-11}\cmidrule(lr){12-17}
     Data & div & ped & bou & mAP & div & ped & bou & mAP & $\Delta_\text{abs}$ & $\Delta_\text{rel}$ & div & ped & bou & mAP & $\Delta_\text{abs}$ & $\Delta_\text{rel}$ & MapTRv2 & PMT \\
     \midrule
     2.5\% & 3.4 & 1.7 & 4.3 & 3.1 & 3.5 & 2.1 & 6.9 & 4.2 & +1.1 & +35\% & 3.5 & 2.1 & 6.9 & 4.2 & +1.1 & +35\% & 2.7 & \textbf{13.6} \\
     5\% & 5.6 & 7.4 & 9.6 & 7.5 & 8.4 & 13.2 & 16.6 & 12.7 & +5.2 & +69\% & 8.3 & 13.3 & 16.8 & 12.8 & +5.3 & +71\% & 6.1 & \textbf{14.8} \\
     10\% & 9.7 & 13.3 & 15.5 & 12.8 & 12.1 & 16.2 & 22.3 & 16.9 & +4.1 & +32\% & 15.5 & 17.2 & 23.8 & \textbf{18.8} & +6.0 & +47\% & 9.6 & 16.2 \\
     25\% & 13.2 & 17.9 & 25.2 & 18.8 & 15.1 & 19.4 & 28.1 & 20.9 & +2.1 & +11\% & 18.8 & 19.2 & 30.7 & \textbf{22.9} & +4.1 & +22\% & 15.9 & 19.9 \\
     50\% & 17.6 & 23.5 & 29.7 & 23.6 & 16.5 & 24.8 & 32.2 & 24.5 & +0.9 & +4\% & 20.0 & 26.9 & 32.7 & \textbf{26.5} & +2.9 & +12\% & 19.7 & 22.8 \\
     \midrule
     100\% & 20.0 & 26.9 & 33.2 & 26.7 & & & & & & & & & & & & & 25.4 & \\
     \bottomrule
   \end{tabular}
   \end{adjustbox}
 \end{table*}

For the nuScenes geographical split by Lilja et al.~\cite{Lilja_geosplit_2024}, \cref{tab:nuscenes_geolilja} reports per-class results of MapMT, both within the sample budget of PMT and with the full MapMT schedule.

\paragraph{Sample Budget}
The sample budget of PMT corresponds to roughly 27k to 40k MapMT iterations, depending on the labeled fraction.
With 2.5\% labeled data, the full MapMT schedule of 25k iterations lies within this budget, so both settings are identical.
With 5\%, the full schedule improves mAP by only 0.1.
With more labeled data, the budget covers only a fraction of the MapMT schedule and ends before the final learning rate decay, so MapMT improves further with its full schedule.
With 50\% labeled data and the PMT budget, dividers even fall below the baseline, presumably because these thin elements require precise localization and improve mainly late in training.

\paragraph{Per-Class Gains}
With its full schedule, MapMT improves every class at every fraction and nearly matches full supervision with 50\% labeled data.
As on the nuScenes StreamMapNet split, boundaries gain most up to 10\% labeled data, while dividers and pedestrian crossings gain most with more labels.
The gain is smallest with 2.5\% labeled data, where dividers hardly improve.
This again suggests that a class benefits substantially only once the teacher detects it with sufficient confidence.

\paragraph{Comparison with PMT}
The supervised MapTRv2 baseline reported by PMT is trained for 24 epochs on each labeled subset and is weaker than ours at every fraction, as ours uses the longer, subset-dependent schedule described in~\cref{sec:eval_implementation}.
Gains relative to the respective baselines are therefore not directly comparable, so we compare MapMT and PMT by absolute mAP.
The pseudo-labels of PMT stem from external models and do not improve with more labeled data, whereas the teacher of MapMT does.
Accordingly, the gain of PMT over its own baseline shrinks from 10.9 to 3.1~mAP between 2.5\% and 50\% labeled data, which suggests that the benefit of its pseudo-label pretraining fades with more labels.
With 50\% labeled data, PMT even falls below our supervised baseline.

\section{Dataset Splits}
 \label{sec:suppl_splits}

 \Cref{tab:suppl_split_av2_smn,tab:suppl_split_ns_smn,tab:suppl_split_av2_multidrive,tab:suppl_split_ns_geo} list the labeled subsets of all splits, both in total and per city or location.
For Argoverse~2, the city abbreviations are Austin (ATX), Detroit (DTW), Miami (MIA), Palo Alto (PAO), Pittsburgh (PIT), and Washington, D.C. (WDC).
The nuScenes dataset was recorded in Boston and Singapore, and we stratify by its four map locations: Boston Seaport and the Singapore districts One North, Queenstown, and Holland Village.

\paragraph{Subset Sampling}
As described in~\cref{sec:eval_datasets}, labeled subsets consist of complete logs for Argoverse~2 and complete scenes for nuScenes.
The subsets are nested and contain at least one log or scene per city or location.
For the StreamMapNet and geographical splits, we sample them stratified by city or location and use the remaining training data as unlabeled data.
Since whole logs or scenes are selected, the smallest subsets deviate slightly from their nominal fractions.
On the geographical split, we use 25\% instead of 20\% labeled data to match the fractions of PMT~\cite{lowens_pseudomaptrainer_2025} and train MapMT for 103k iterations at 25\%.

\paragraph{Multi-Drive Split}
Following MapGCLR~\cite{merkert_mapgclr_2026}, the multi-drive split draws the labeled subsets up to 20\% from single-traversal logs and uses a fixed unlabeled set of 714 multi-traversal logs.
Below 20\% labeled data, the remaining single-traversal logs are unused.
The nominal fractions refer to a pool of about 155.7k frames, so all 893 training logs correspond to 90\%, and the 20\% subset, which contains all single-traversal logs, covers 18\% of the pool.
In contrast to the stratified splits, the city distributions of the labeled and unlabeled sets differ.
At 20\% labeled data, for example, Pittsburgh contributes 8.9\% of the labeled but 44.5\% of the unlabeled frames.

\paragraph{Comparison of Argoverse~2 Splits}
Although the StreamMapNet split has fewer labeled frames at each fraction from 2.5\% to 20\%, the supervised MapTRv2 baseline is 2.1 to 3.5~mAP stronger on it than on the multi-drive split (\cref{tab:smn_supp,tab:comparison_mapgclr}).
With MapMT, mAP is 3.6 higher on the StreamMapNet split at 2.5\%, while the results differ by at most 0.7~mAP from 5\% to 20\%.
The larger gains on the multi-drive split from 5\% to 20\% thus mainly stem from the weaker baseline, which is likely caused in part by its shorter training schedule.
Following MapGCLR~\cite{merkert_mapgclr_2026}, the multi-drive baseline is trained for 12 labeled epochs, \ie roughly four to nine times fewer iterations than on the StreamMapNet split.
MapMT is also trained for fewer iterations on the multi-drive split.
Its budget of 12k iterations at 2.5\% corresponds to roughly 12 labeled epochs and scales linearly with the labeled fraction, which gives 24k, 47k, and 94k iterations at 5\%, 10\%, and 20\%, compared with 25k, 50k, 75k, and 100k on the StreamMapNet split.
Since MapMT reaches similar results on both splits at 5\% despite half the budget, the shorter schedule only partly explains the gap at 2.5\%.
Differences in the labeled and validation data, as well as in the city distributions, may also contribute.

\begin{table*}[t]
  \centering
  \caption{Labeled subsets of the Argoverse~2 StreamMapNet split~\cite{yuan_streammapnet_2024} per city. Each cell lists logs / frames. All remaining logs form the unlabeled set.}
  \label{tab:suppl_split_av2_smn}
  \footnotesize
  \setlength{\tabcolsep}{4pt}
  \begin{tabular*}{\textwidth}{@{\extracolsep{\fill}}l r rrrrrr@{}}
    \toprule
    Subset & Total & ATX & DTW & MIA & PAO & PIT & WDC \\
    \midrule
    Full train set & 746 / 117{,}171 & 25 / 3{,}907 & 83 / 13{,}034 & 283 / 44{,}346 & 17 / 2{,}662 & 232 / 36{,}286 & 106 / 16{,}936 \\
    \midrule
    2.5\% labeled & 20 / 3{,}131 & 1 / 156 & 2 / 315 & 7 / 1{,}096 & 1 / 156 & 6 / 940 & 3 / 468 \\
    5\% labeled & 37 / 5{,}792 & 1 / 156 & 4 / 628 & 14 / 2{,}193 & 1 / 156 & 12 / 1{,}877 & 5 / 782 \\
    10\% labeled & 74 / 11{,}625 & 2 / 313 & 8 / 1{,}256 & 28 / 4{,}385 & 2 / 312 & 23 / 3{,}598 & 11 / 1{,}761 \\
    20\% labeled & 149 / 23{,}439 & 5 / 781 & 17 / 2{,}699 & 57 / 8{,}931 & 3 / 469 & 46 / 7{,}193 & 21 / 3{,}366 \\
    50\% labeled & 373 / 58{,}566 & 12 / 1{,}875 & 42 / 6{,}612 & 142 / 22{,}280 & 8 / 1{,}251 & 116 / 18{,}142 & 53 / 8{,}406 \\
    \bottomrule
  \end{tabular*}
\end{table*}

\begin{table*}[t]
  \centering
  \caption{Labeled subsets of the nuScenes StreamMapNet split~\cite{yuan_streammapnet_2024} per location. Each cell lists scenes / frames. All remaining scenes form the unlabeled set.}
  \label{tab:suppl_split_ns_smn}
  \footnotesize
  \setlength{\tabcolsep}{4pt}
  \begin{tabular*}{\textwidth}{@{\extracolsep{\fill}}l r rrrr@{}}
    \toprule
    Subset & Total & Boston & One North & Queenstown & Holland Village \\
    \midrule
    Full train set & 698 / 28{,}008 & 372 / 14{,}933 & 161 / 6{,}433 & 99 / 3{,}985 & 66 / 2{,}657 \\
    \midrule
    2.5\% labeled & 17 / 681 & 9 / 360 & 4 / 160 & 2 / 81 & 2 / 80 \\
    5\% labeled & 35 / 1{,}400 & 19 / 760 & 8 / 319 & 5 / 201 & 3 / 120 \\
    10\% labeled & 70 / 2{,}804 & 37 / 1{,}483 & 16 / 639 & 10 / 402 & 7 / 280 \\
    20\% labeled & 139 / 5{,}579 & 74 / 2{,}967 & 32 / 1{,}282 & 20 / 808 & 13 / 522 \\
    50\% labeled & 349 / 14{,}012 & 186 / 7{,}472 & 80 / 3{,}203 & 50 / 2{,}008 & 33 / 1{,}329 \\
    \bottomrule
  \end{tabular*}
\end{table*}

  \begin{table*}[t]
    \centering
    \caption{Labeled subsets of the Argoverse~2 multi-drive split~\cite{merkert_mapgclr_2026} per city. Each cell lists logs / frames. Up to 20\%, all subsets use
  the same unlabeled set. Below 20\%, the remaining single-traversal logs are unused. The 30\% and 40\% subsets additionally contain multi-traversal logs and are only used for the supervised baseline. Fractions are relative to a pool of about 155.7k frames.}
    \label{tab:suppl_split_av2_multidrive}
    \footnotesize
    \setlength{\tabcolsep}{4pt}
    \begin{tabular*}{\textwidth}{@{\extracolsep{\fill}}l r rrrrrr@{}}
      \toprule
      Subset & Total & ATX & DTW & MIA & PAO & PIT & WDC \\
      \midrule
      All training logs (90\%) & 893 / 140{,}112 & 24 / 3{,}752 & 97 / 15{,}218 & 326 / 51{,}063 & 8 / 1{,}255 & 335 / 52{,}396 & 103 / 16{,}428 \\
      Unlabeled set & 714 / 112{,}008 & 7 / 1{,}094 & 68 / 10{,}677 & 261 / 40{,}889 & 3 / 469 & 319 / 49{,}891 & 56 / 8{,}988 \\
      \midrule
      2.5\% labeled & 26 / 4{,}068 & 4 / 624 & 2 / 312 & 11 / 1{,}720 & 1 / 157 & 2 / 314 & 6 / 941 \\
      5\% labeled & 50 / 7{,}831 & 5 / 780 & 8 / 1{,}256 & 21 / 3{,}288 & 1 / 157 & 3 / 470 & 12 / 1{,}880 \\
      10\% labeled & 98 / 15{,}387 & 9 / 1{,}408 & 11 / 1{,}725 & 37 / 5{,}791 & 5 / 786 & 7 / 1{,}098 & 29 / 4{,}579 \\
      20\% labeled & 179 / 28{,}104 & 17 / 2{,}658 & 29 / 4{,}541 & 65 / 10{,}174 & 5 / 786 & 16 / 2{,}505 & 47 / 7{,}440 \\
      \midrule
      30\% labeled & 297 / 46{,}557 & 18 / 2{,}814 & 41 / 6{,}417 & 108 / 16{,}905 & 6 / 942 & 71 / 11{,}103 & 53 / 8{,}376 \\
      40\% labeled & 397 / 62{,}274 & 19 / 2{,}970 & 52 / 8{,}174 & 146 / 22{,}847 & 6 / 942 & 113 / 17{,}671 & 61 / 9{,}670 \\
      \bottomrule
    \end{tabular*}
  \end{table*}

\begin{table*}[t]
  \centering
  \caption{Labeled subsets of the nuScenes geographical split~\cite{Lilja_geosplit_2024} per location. Each cell lists scenes / frames. All remaining scenes form the unlabeled set.}
  \label{tab:suppl_split_ns_geo}
  \footnotesize
  \setlength{\tabcolsep}{4pt}
  \begin{tabular*}{\textwidth}{@{\extracolsep{\fill}}l r rrrr@{}}
    \toprule
    Subset & Total & Boston & One North & Queenstown & Holland Village \\
    \midrule
    Full train set & 657 / 26{,}379 & 398 / 15{,}990 & 118 / 4{,}711 & 87 / 3{,}504 & 54 / 2{,}174 \\
    \midrule
    2.5\% labeled & 16 / 641 & 10 / 401 & 3 / 118 & 2 / 81 & 1 / 41 \\
    5\% labeled & 33 / 1{,}323 & 20 / 802 & 6 / 238 & 4 / 161 & 3 / 122 \\
    10\% labeled & 66 / 2{,}651 & 40 / 1{,}607 & 12 / 480 & 9 / 362 & 5 / 202 \\
    25\% labeled & 166 / 6{,}672 & 100 / 4{,}022 & 30 / 1{,}199 & 22 / 886 & 14 / 565 \\
    50\% labeled & 329 / 13{,}206 & 199 / 7{,}990 & 59 / 2{,}356 & 44 / 1{,}771 & 27 / 1{,}089 \\
    \bottomrule
  \end{tabular*}
\end{table*}

\section{Additional Qualitative Results}
\label{sec:suppl_qualitative}

\begin{figure*}[t]
  \centering
  \includegraphics[width=\linewidth,height=0.92\textheight,keepaspectratio]{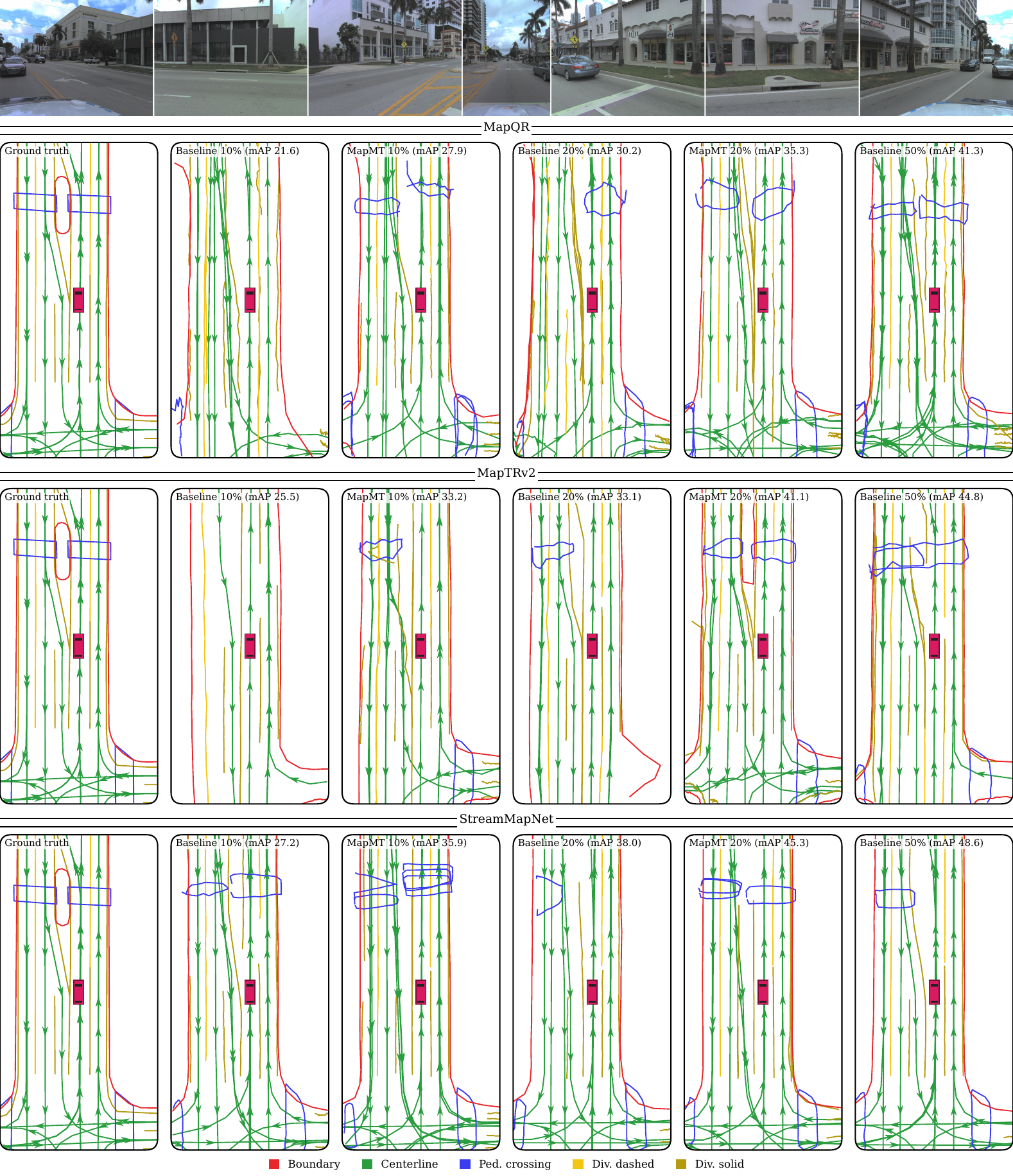}
  \caption{Additional qualitative results on Argoverse~2 for a straight road with pedestrian crossings ahead of and an intersection behind the ego vehicle.
    Top: ring cameras. Rows: MapQR, MapTRv2, and StreamMapNet. Columns: ground truth, baseline and MapMT with 10\% and 20\%, and baseline with 50\% labeled data.
    Panel titles give the mAP on the full validation set.
    For MapQR and MapTRv2, MapMT recovers pedestrian crossings ahead, and for MapTRv2 also the intersecting road behind the ego vehicle.}
  \label{fig:qual_10_20_50pct_combined}
\end{figure*}

\begin{figure*}[t]
  \centering
  \includegraphics[width=\linewidth,height=0.92\textheight,keepaspectratio]{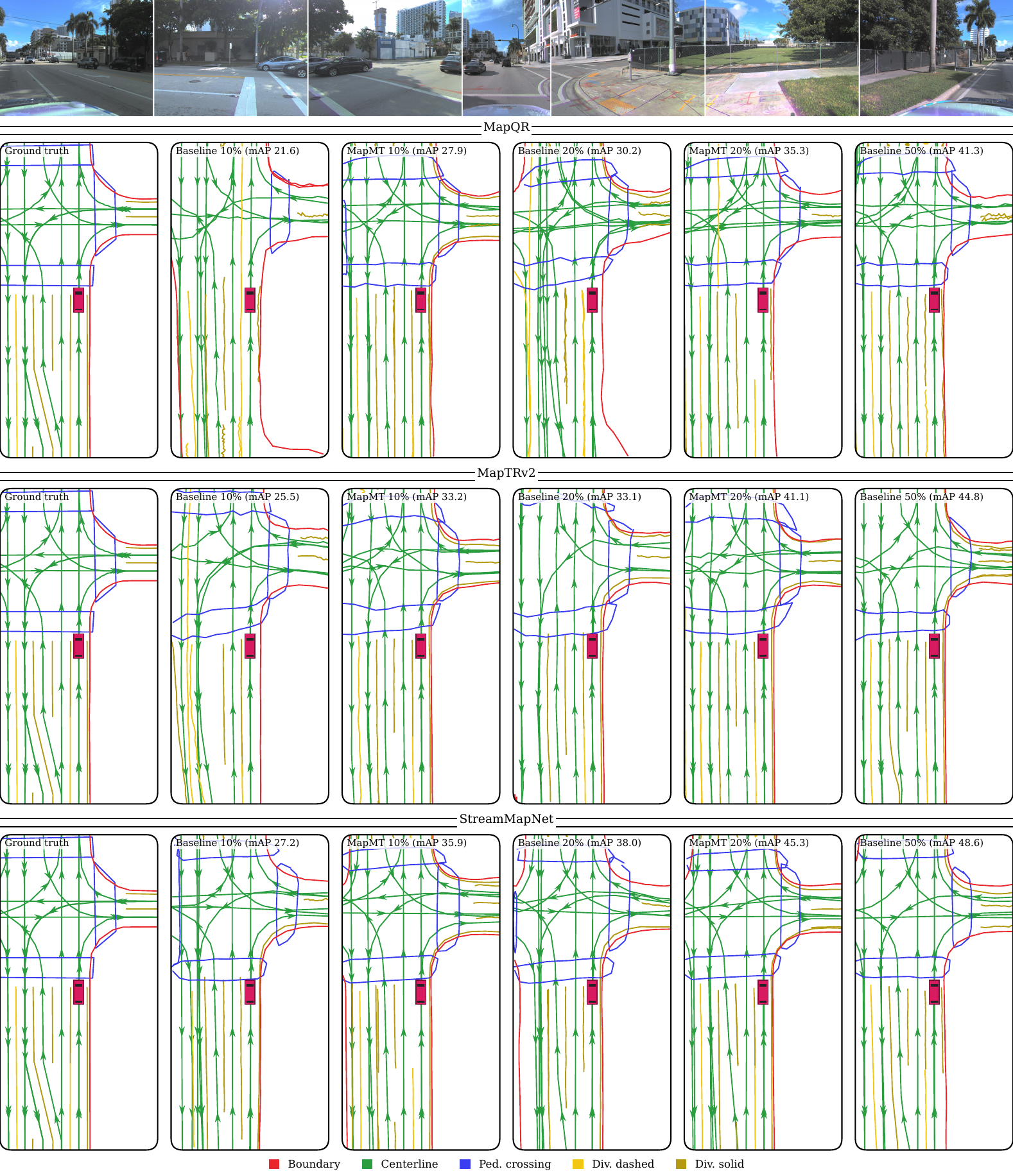}
  \caption{Additional qualitative results on Argoverse~2 for an intersection ahead of the ego vehicle.
    Top: ring cameras. Rows: MapQR, MapTRv2, and StreamMapNet. Columns: ground truth, baseline and MapMT with 10\% and 20\%, and baseline with 50\% labeled data.
    Panel titles give the mAP on the full validation set.
    MapMT recovers the crossing near the ego vehicle for MapQR and reduces distorted boundaries and crossings.}
  \label{fig:qual_10_20_50pct_combined_2}
\end{figure*}

\begin{figure*}[t]
  \centering
  \includegraphics[width=\linewidth, trim=0 12pt 0 0, clip]{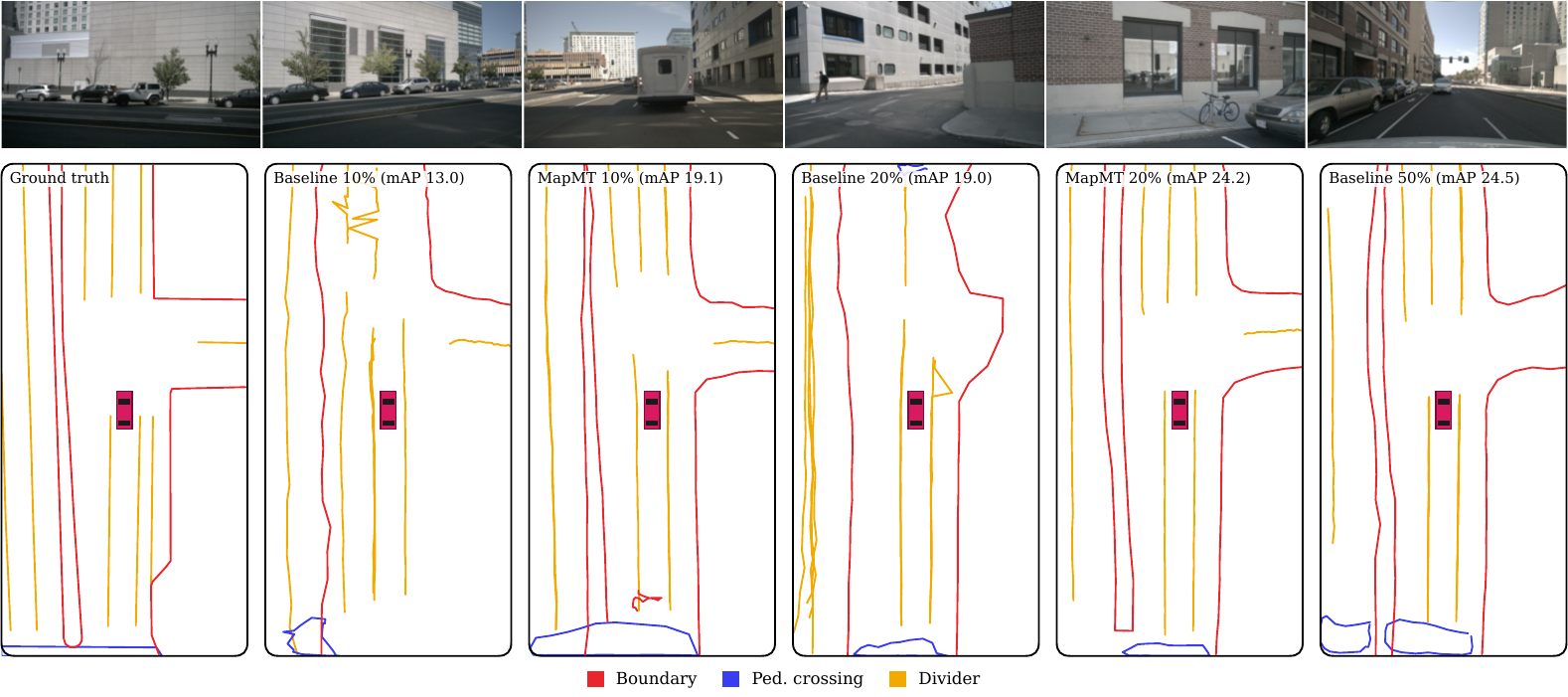}
  \includegraphics[width=\linewidth]{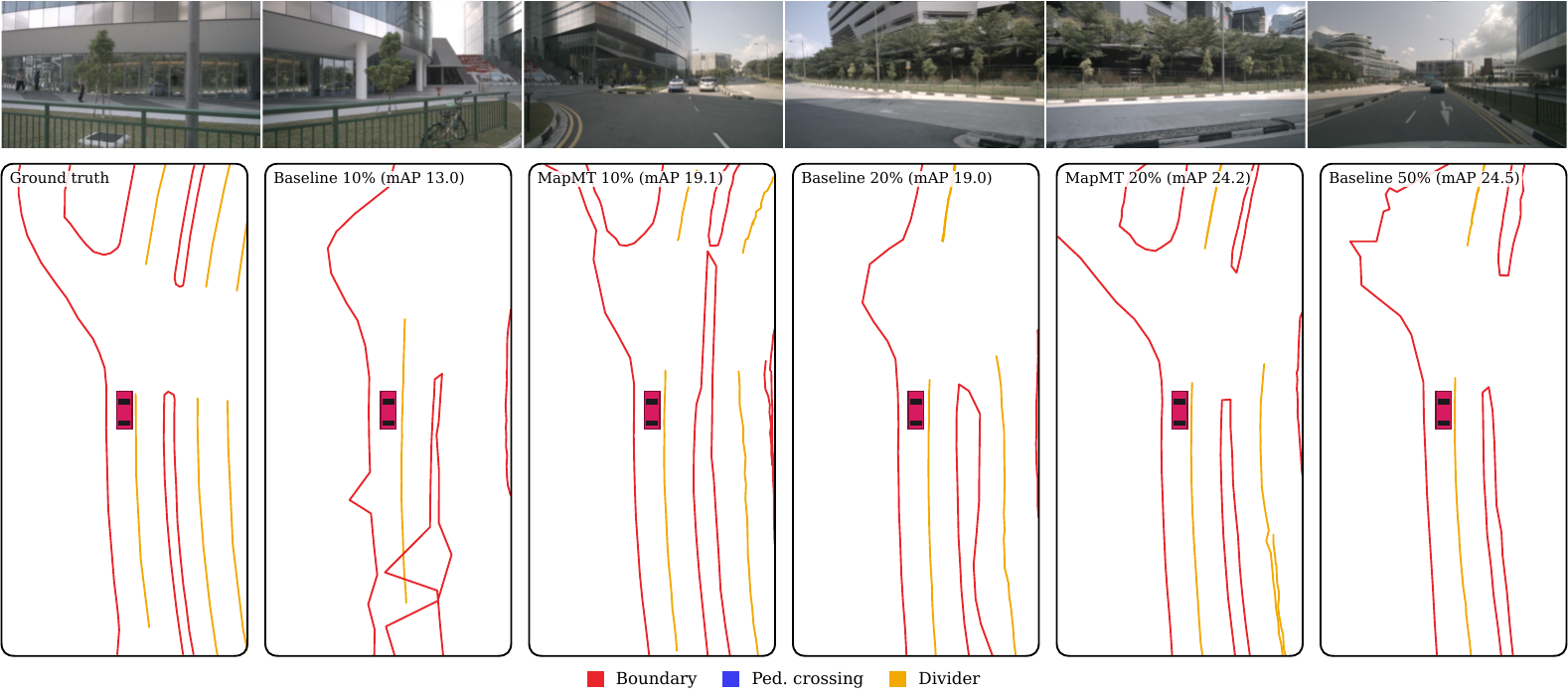}
  \caption{Additional qualitative results on nuScenes for MapTRv2 in two scenes.
    Above each scene: surround cameras. Columns: ground truth, baseline and MapMT with 10\% and 20\%, and baseline with 50\% labeled data.
    Panel titles give the mAP on the full validation set.
    MapMT predicts more coherent road boundaries than the baselines with the same labeled data.}
  \label{fig:qual_nus_10_20_50pct_MapTRv2}
\end{figure*}

In addition to~\cref{fig:qual_10pct_combined_maptrv2_streammapnet_rot90}, \cref{fig:qual_10_20_50pct_combined,fig:qual_10_20_50pct_combined_2} show two further Argoverse~2 scenes for all three architectures, and \cref{fig:qual_nus_10_20_50pct_MapTRv2} shows two nuScenes scenes for MapTRv2.
In most scenes, the baselines with 10\% labeled data miss or distort elements away from the ego vehicle, such as pedestrian crossings and the boundaries of side roads.

\paragraph{Argoverse~2}
On the straight road (\cref{fig:qual_10_20_50pct_combined}), the MapQR and MapTRv2 baselines with 10\% labeled data miss both pedestrian crossings ahead, whereas the StreamMapNet baseline already detects them.
With MapMT, MapQR recovers both crossings and MapTRv2 one of them, while StreamMapNet predicts each crossing twice.
Behind the ego vehicle, the MapTRv2 baselines with 10\% and 20\% labeled data miss the intersecting road, whereas MapMT with 10\% already recovers its centerlines and the adjacent pedestrian crossing.
The median island ahead is missed by all baselines, including 50\%, and partially predicted only by MapTRv2 with MapMT at 20\%.
At the intersection (\cref{fig:qual_10_20_50pct_combined_2}), MapQR with MapMT recovers the crossing near the ego vehicle that is absent from its 10\% baseline.
However, the predicted centerlines remain crowded in parts of the intersection.

\paragraph{nuScenes}
On nuScenes (\cref{fig:qual_nus_10_20_50pct_MapTRv2}), MapMT produces more coherent road boundaries.
In the first scene, it recovers the side-road boundary distorted by the 20\% baseline, but predicts a small spurious boundary fragment with 10\% labeled data.
In the second scene, it avoids the irregular boundary of the 10\% baseline, and with 20\% it reproduces the curved side road at the top left more accurately than the 50\% baseline.
This is consistent with the boundary AP of MapTRv2 with 10\% labeled data, which increases from 23.7 to 33.3 with MapMT (\cref{tab:smn_supp}).

\paragraph{Unlabeled Data \vs Additional Labels}
In several scenes, MapMT is visually close to the baseline with twice or more labeled data.
This matches the quantitative results: on Argoverse~2, MapTRv2 with MapMT at 10\% reaches 33.2~mAP, compared with 33.1~mAP for the 20\% baseline, and on nuScenes, MapMT at 20\% reaches 24.2~mAP, compared with 24.5~mAP for the 50\% baseline.
However, this does not hold for every model and fraction.
On Argoverse~2, MapQR with MapMT at 10\% remains below the 20\% baseline (27.9 \vs 30.2~mAP), and StreamMapNet with MapMT at 20\% remains below the 50\% baseline (45.3 \vs 48.6~mAP).
Typical remaining errors of MapMT are duplicate pedestrian crossings with irregular shapes and crowded centerlines.
Finally, discrepancies with the ground truth may reflect either prediction errors or missing annotations.

\providecommand{\qualfigdir}{figs}
\providecommand{\qualfigdir}{figs}

\providecommand{\qualfigdir}{figs}

\end{document}